\ifdefined\pdfinfoomitdate\pdfinfoomitdate=1\fi
\ifdefined\pdftrailerid\pdftrailerid{}\fi
\documentclass[11pt,letterpaper]{article}
\usepackage[margin=1.05in,headheight=15pt,headsep=13pt,footskip=24pt]{geometry}
\usepackage{amsmath,amssymb,booktabs,graphicx,xcolor,fancyhdr,microtype}
\usepackage{hyperref}
\definecolor{ink}{RGB}{19,45,68}
\definecolor{green}{RGB}{0,93,96}
\hypersetup{colorlinks=true,urlcolor=green,linkcolor=green,citecolor=green,pdftitle={From Predictive Information to Intervention Value in Time Series Foundation Models},pdfauthor={Lilian Xu and Bertrand Hassani}}
\newcommand{\E}{\mathbb E}
\newcommand{\lead}[1]{\par\medskip\noindent\textbf{#1}\enspace}
\newcommand{\captext}[1]{\par\smallskip{\small\noindent #1\par}\medskip}
\newcommand{\tablemark}[1]{\par\refstepcounter{table}\label{#1}}
\newcommand{\tabletext}[1]{\captext{\textbf{Table \thetable.}\enspace #1}}
\newcommand{\plot}[3]{\par\medskip\refstepcounter{figure}\label{#1}\noindent#2\par\captext{\textbf{Figure \thefigure.}\enspace #3}}
\newcommand{\tabstart}{\par\medskip\begingroup\small\centering\renewcommand{\arraystretch}{1.13}}
\newcommand{\tabend}{\par\endgroup}
\newcommand{\C}{\mathrm{C3}}
\newcommand{\loss}{\mathcal L}
\newcommand{\pred}{V_{\mathrm{pred}}}

\newcommand{\addressaccent}[2]{\ifdefined\pdfliteral\pdfliteral direct {/Span << /ActualText <FEFF#1> >> BDC}\fi#2\ifdefined\pdfliteral\pdfliteral direct {EMC}\fi}
\DeclareUnicodeCharacter{00C9}{\addressaccent{00C9}{\'E}}
\DeclareUnicodeCharacter{00E9}{\addressaccent{00E9}{\'e}}
\DeclareUnicodeCharacter{00F4}{\addressaccent{00F4}{\^o}}
\expandafter\def\csname alt-five-questions\endcsname{A redundant view changes accuracy. With an identical recent suffix the signal loading rises from 0.044 to 0.262. Amplification saves 2.75 percent without recurrence and costs 1.83 percent with it. Scaling reproduces 91.72 percent of the contrast. Earlier observations help selection on the first step. German amplification costs 2.74 percent as issued and saves 4.13 percent after adjustment.}
\expandafter\def\csname alt-decision-memory\endcsname{One forecast origin and three selector windows. Paired ridge saves 146.14, minus 7.49 and 138.65 millionths on the two steps and the direct change. Only the first and direct gains have positive lower limits. Estimated shares at 512, 1024 and 2048 rows are minus 0.11, 5.16 and 4.89 percent. Original intervals all cross zero. Post hoc lower limits are positive at both longer windows.}
\expandafter\def\csname alt-intervention-design\endcsname{Example weights for target plus companions. Original N 0.60 plus 0.40, W 3/7 plus 4/7, C3 0.84 plus 0.56, G 0.60 plus 0.80. G and C3 share total 1.40. G and W double the odds.}
\expandafter\def\csname alt-matched-effects\endcsname{G and C3 save loss without recurrence and cost loss with recurrence. W costs loss in both tasks. The initial recurrent G versus C3 interval spans zero. In the new sample G overtakes C3 at the longer recurrent length while the original still wins. See Tables 1 and 6 for numerical results.}
\expandafter\def\csname alt-paired-changes\endcsname{Exploratory changes in thousandths with paired marginal 95 percent intervals. G -0.07553 [-0.38554, +0.23679]. C3 -1.53157 [-1.83621, -1.22439]. G relative to C3 +1.45604 [+1.33812, +1.57710].}
\expandafter\def\csname alt-earlier-history\endcsname{Savings in thousandths in order LL, OL, LO, OO, interaction. G at p 0.6 gives +4.713, -8.033, -6.805, -4.112, +15.439. C3 at p 0.6 gives +3.263, -10.829, -11.073, -5.489, +19.676. G at p 0 gives +7.887, +3.973, +0.990, +12.923, +15.848.}
\expandafter\def\csname alt-german-sensitivity\endcsname{Fixed fits with five paired design standard errors. Issued G saving changes from -5.790 to +0.262 thousandths after exclusion and the latter interval crosses zero. Both edits gain with the history mean at 21 and 19 sites.}
\newcommand{\visual}[2]{%
\ifdefined\pdfliteral\pdfliteral direct {/Figure << /Alt (\csname alt-#1\endcsname) >> BDC}\fi%
#2%
\ifdefined\pdfliteral\pdfliteral direct {EMC}\fi}

\begin{document}
\thispagestyle{plain}
\begin{center}
{\LARGE\bfseries\color{ink} From Predictive Information to Intervention Value\\[1pt]
in Time Series Foundation Models\par}
\vspace{8pt}
{\large Lilian Xu\textsuperscript{1*} and Bertrand Hassani\textsuperscript{2,3,4,5}\par}
\vspace{5pt}
{\small
\textsuperscript{1}Quant AI Lab, Paris, France\\[1pt]
\textsuperscript{2}QUANT AI Lab, C. de Arturo Soria, 122, 28043 Madrid, Spain\\[1pt]
\textsuperscript{3}Department of Computer Science, University College London,\\
Gower Street, London WC1E 6EA, UK\\[1pt]
\textsuperscript{4}Centre d’Économie de la Sorbonne (CES), Maison des Sciences Économiques (MSE),\\
Université Paris 1 Panthéon-Sorbonne, 106-112 Boulevard de l’Hôpital, 75013 Paris, France\\[1pt]
\textsuperscript{5}Institut Louis Bachelier, Palais Brongniart, 28 Place de la Bourse, 75002 Paris, France\par}
\vspace{6pt}
{\small\href{mailto:lilian.xu@quant.global}{lilian.xu@quant.global}
\enspace$\cdot$\enspace
\href{mailto:bertrand.hassani@quant.global}{bertrand.hassani@quant.global}\par}
{\small * Corresponding author: Lilian Xu\par}
\end{center}

\begin{center}\textbf{Abstract}\end{center}
{\small\noindent If observing another time series helps a forecaster, should the model give it more weight? Even a redundant view can change accuracy, and the same recent signal can elicit different responses. We isolate the value of amplification by comparing two Gaussian tasks with equal optimal gains from companion series. On 18,432 matched pairs, doubling companion contributions in Chronos-2 reduced quantile loss by 2.75\% without target recurrence and raised it by 1.83\% with recurrence. Scaling the entire cross-series attention output in its original proportions reproduced 91.72\% of the contrast in absolute savings. Can earlier observations guide the choice of intervention? In a separate study of 18,432 sets of histories, Chronos-2 always saw 2,048 observations. A learned rule seeing 1,024 beat the best fixed choice among four forecasts on a bounded criterion, yet saved only 0.04\% of native loss before clipping. Earlier observations retained value for an ideal chooser. The learned rule showed no clear further gain. At 21 German stations amplification raised loss by 2.74\% as issued but lowered it by 4.13\% after matched smooth adjustment using the target history mean. Removing two influential stations preserved the adjusted gain and left the issued ranking uncertain.\par}

\section{Introduction}
At 83 US weather stations, adding surface temperature and solar radiation to soil temperature histories reduced the average quantile loss of Chronos-2~\cite{chronos} by 8.36\%. Yet doubling their contributions increased estimated loss by 1.83\% relative to the original multivariate forecast. This cost remains uncertain. Its numerical agreement with the recurrent simulation above is coincidental (Section~\ref{field}).

A useful input may already receive too much weight. Removing it and amplifying it could then both hurt. Access tells us what the model gains from seeing the series. Sensitivity tells us how the output moves. Neither tells us whether a particular change moves it closer to the outcome.

We hold optimal predictive gains fixed and vary the forecasting task. We then compare selective amplification with a change of equal total weight, ask when a user can learn to choose among forecasts and test whether rankings survive equal opportunities for adjustment.
\newpage
\plot{five-questions}{\visual{five-questions}{\includegraphics[width=\linewidth]{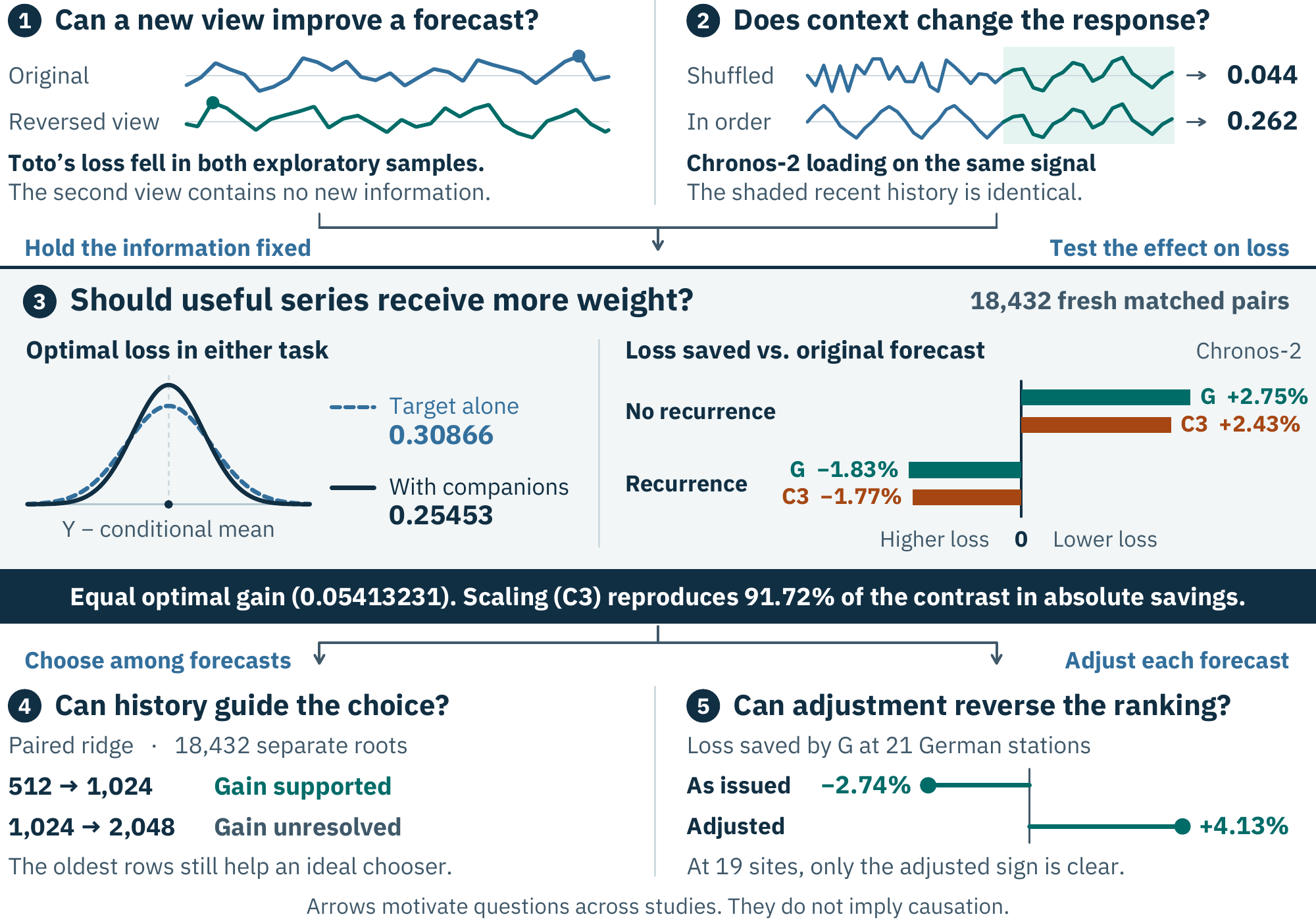}}}{\textbf{From information to action.} Arrows motivate comparisons across studies. The traces are schematic. Panel 3 shows Gaussian residuals about each conditional mean and optimal loss over nine deciles. Bars compare doubling companion contributions (G) and scaling the whole read (C3) with the native forecast across two lengths. Panel 4 varies what the chooser sees. Panel 5 uses matched smooth adjustment with the target history mean.}

\lead{Related work.}
An optimal forecast depends on the information available and the loss \cite{gneiting,holzmann}. A constrained predictor may benefit even from a different encoding \cite{xu}. Chen and Yeh \cite{copies} show that exact copies can shift forecasts. Choi, Park and Cho \cite{importance} distinguish dependence, predictive utility and reliance measured by perturbing inputs. Controlled channel relationships \cite{fail} and tests that suppress within-series prediction \cite{mind} reveal when models can learn across series.

Fore et al.\ \cite{fore} separate pooling from learned weighting in Chronos-2 by replacing attention weights. We hold total weight equal at a common head input and vary the odds of attending to companions. This tests how much targeting adds to scaling. The reversal persists from 512 initial pairs to 18,432 new pairs.

Choosing an edit adds another information problem (Figure~\ref{five-questions}). We compare what an ideal chooser could gain with what a fitted rule recovers on held-out histories. Finally, work on recalibration and score decomposition \cite{ash,puke} motivates comparing complete procedures, giving each forecast the same predictors, data and fitting objective.

\newpage
\section{What can an additional series change?}\label{framework}
For loss $\loss$ and observations generating $\mathcal I$, let $R^*(\mathcal I)=\inf_q\E\loss(Y,q)$ over $\mathcal I$-measurable actions. Adding companions to the target history expands $\mathcal I_0$ to $\mathcal I_1$, so $\pred=R^*(\mathcal I_0)-R^*(\mathcal I_1)\ge0$. Appending a measurable transformation $g(X)$ to $X$ leaves $\sigma(X,g(X))=\sigma(X)$ and hence gives $\pred=0$. A network can still respond differently to the two arrays.

\lead{Two views of one sensor.}\label{views}
Two noisy sensors observe one stationary autoregression. We use two previously examined samples of 256 independent histories each. Toto 2.0 \cite{toto} predicts 32 readings of the first from its 512 readings $X$. We add either the second sensor or a view of $X$ alone, reversed as $X_{|507-t|}$ or held from index 507 as $X_{\min(t,507)}$, $0\le t\le511$. Under the two-sensor conditional law the second sensor lowers estimated optimal loss by 162.94 and 216.19 millionths of scaled twice pinball loss. Neither copy can do so.

Yet the reversed view saves 434.2 and 304.5 millionths for Toto relative to $X$ alone (paired SEs 207 and 124). The held view costs 2,815.2 and 1,525.8 (SEs 789 and 318). These exploratory controls followed the sensor comparison. The genuine sensor saves 214.8 $[-44.0,473.7]$ and 255.1 $[2.2,508.1]$ in separate 29-comparison Bonferroni--Student families. The second lower bound is borderline. Neither optimal gain met the planned threshold for testing use of the relation. These results cannot rank the views.

The stationary AR(1) state has unit innovation variance, fair coefficient sign and magnitude uniform on $[0.5,0.98]$. Independent Gaussian errors have common SD log-uniform on $[0.1,1]$. The first 508 target readings set the interdecile scale. The reference integrates unknown parameters numerically.

\lead{What an adjustment can recover.}
For procedure $e$, let $\mathcal X_e$ contain its forecast and allowed predictors. Conditional on fitting data, a fitted rule in class $\mathcal C$ satisfies
\[
 R^*(\sigma(\mathcal X_e))\ \le\ \inf_{f\in\mathcal C}\E\loss(Y,f(\mathcal X_e))\ \le\ R_e^{\rm fit}.
\]
Invertible recoding preserves the unrestricted optimum. Equivalent attainable actions, for instance closure under composition in both directions, preserve the class optimum. Fitting can lose even if the class includes the identity. Write $S_e=R_N-R_e$ for saving relative to the original forecast N and $A_e=R_e^{\rm issued}-R_e^{\rm fit}$. Then
\begin{equation}\label{recover}
 S_e^{\rm fit}=S_e^{\rm issued}+A_e-A_N .
\end{equation}
An initially harmful intervention finishes ahead after fitting precisely when $A_e-A_N>-S_e^{\rm issued}$. 
\lead{A reversal with equal information.}\label{scale}
Let $f$ be uniform on $\{-1,0,1\}$, independent of a fair sign $d$. History $(f,-f,4d,0)$ has mean $d$. The outcome is $f$. The issued medians are $m_N=f+|f|/4$ and $m_G=f+d/2$. Either median together with $d$ determines $f$. The second median alone cannot. At $m_G=1/2$ both $(f,d)=(0,1)$ and $(1,-1)$ are possible. Issued mean absolute errors are $1/6$ and $1/2$. Since $\E m_N=1/6$, $\mathrm{Var}(m_N)=49/72$ and $\mathrm{Cov}(m_N,f)=2/3$, population least squares on $(1,m,d)$ predicts $(48m_N-8)/49$ or $m_G-d/2$. Errors average $16/147$ and zero. Only the second encoding admits exact affine decoding.

\newpage
\section{Does the same signal elicit the same response?}\label{response}
If changing the representation changes the forecast, which inputs does the model use? A response can be large and still point to the wrong lag. In a Gaussian experiment we reverse the earlier record to change the predictive delay from one to two steps. We append the same recent query to each history and vary its last two companion values separately. The optimal response of the mean forecast across eight leads and nine deciles turns $45^\circ$ toward the earlier input. We evaluate accuracy on leads 1--2, where the laws differ.

Across 96 independent blocks, the geometric mean response magnitude for Timestral was 4.92 times that for \mbox{Chronos-2} (marginal 95\% limits 4.53--5.34). Their response vectors turned $33.24^\circ$ and $29.21^\circ$, closing 62.8\% and 15.6\% of the loss gap from marginal to optimal forecasts. TimesFM-3 responded more strongly than Chronos-2 yet turned only $2.74^\circ$ and closed 12.9\%. On 32 separate blocks, extending Chronos-2's input from 512 to 4,096 observations lowered log magnitude by 0.184 [0.053, 0.313]. Two queries per block share a history (Appendix~\ref{probes}).

\lead{Changing the order of earlier observations.}\label{prefix}
We fix both companions and the final 512 targets. We present 496 separately generated seasonal targets in order or shuffled. On 128 Chronos-2 pairs with signal strength 0.40, signed perturbations of companion windows yield a loading of 0.044 after shuffling and 0.262 in order, against an ideal of one. The increase of 0.218 [0.182, 0.256] clears the margin of 0.05. Loading on an irrelevant seasonal target lag also rises, from 0.003 to 0.160.

The component of squared median error from slope mismatch drops by 0.134 while unexplained variation rises by 0.090. The net reduction against the conditional mean, 0.044 [0.021, 0.067], leaves the required tenth of comparator error (about 0.030) unresolved. The three Holm tests use individual 98.33\% limits (Appendix~\ref{probes}). Replacing the unrelated earlier sequence by about 500 readings following the true relation lowers loading by 0.054 [0.010, 0.097] at 1,024 steps (secondary 95\% limits). The ordering at 2,048 remains uncertain.

\lead{What unperturbed forecasts tell us.}\label{natural}
For Timestral \cite{timestral}, removing an irrelevant perturbation changed the contrast beyond tolerance. We instead regress the unperturbed median on the conditional mean within leads. On 768 new strong-signal pairs this loading fell by 0.0824 [0.0643, 0.1002] from shuffled to seasonal history. The two models thus use different response measures. Exchanging gates and companion messages almost transfers the loading, but matched noise also moves it enough to fail an equivalence check (Appendix~\ref{gates}). The natural change uses 98.75\% limits. Joint transfer puts the permuted receiver 0.0056 above the original seasonal loading and the seasonal receiver 0.0159 below the original permuted loading (90\% limits [0.0011, 0.0099] and $[-0.0218,-0.0100]$).

In the permuted case matched noise changes loading by $-0.0373$ $[-0.0426,-0.0321]$. The 90\% limits cross the $-0.04$ boundary. The original analysis checked only selected components, although the criterion also covers joint transfer. Restriction to the last encoder and decoder tokens changes the seasonal loading by $-0.0082$ instead of $+0.0665$. No held-out prediction was evaluated. These probes measure how forecasts move. To learn whether they move in a useful direction, we must compare losses after an intervention.

\newpage

\section{When does amplification improve a forecast?}\label{sec:matched}

For independent centered Gaussian white noises $X,Z,\epsilon$ with variances $1,1,0.68$, let

\begin{equation}\label{law}
Y_t=aY_{t-8}+0.4X_{t-8}+0.4Z_{t-b}+\epsilon_t .
\end{equation}

Use the stationary solution with $b=16$. Compare no recurrence (L, $a=0$) and recurrence (O, $a=0.6$). At origin $T$ we observe all histories through $T$. For leads 1--8 the two relevant companion values are visible but have yet to enter any observed target. The eight residue chains are independent. Subtracting the known $aY_{T+h-8}$ leaves the same joint law of residuals and driving windows, although the marginal target SD rises from 1 to 1.25.

\lead{Matching optimal gains.} We average ordinary pinball loss $\rho_\tau(y-q)=(y-q)(\tau-\mathbf 1\{y<q\})$ over nine deciles $\tau=0.1,\dots,0.9$ and eight leads. For $Y\sim N(\mu,\sigma^2)$ and $z=(q-\mu)/\sigma$, integrating the lower normal tail gives
\begin{equation}
\ell_\tau(q)=\E\rho_\tau(Y-q)=\sigma\phi(z)+(q-\mu)(\Phi(z)-\tau).
\label{eq:pin}
\end{equation}

Here $\Phi,\phi$ are the standard normal distribution and density. The derivative $\Phi(z)-\tau$ vanishes at the true quantile, so optimal average risk is $k\sigma$ with $k=\sum_\tau\phi(\Phi^{-1}(\tau))/9=0.30865923$. Observing the companions lowers conditional variance from 1 to 0.68 in both tasks. Optimal loss falls to 0.25452692 and $\pred=k(1-\sqrt{0.68})=0.05413231$. The equality is exact for continuous histories. We score from rounded inputs as specified in Appendix~\ref{impl}. The model must handle the shift and its own normalization. Equal optimal risks leave the sign of the intervention effect open.

\lead{Separating relative weight from total weight.}\label{dose}
At a Chronos-2 group attention head \cite{chronos}, write the target output as $z=\alpha v+c$, where $\alpha$ is the self weight, $v$ the target value and $c$ the weighted sum of companion values. We edit target rows in every head and token before projection in group blocks 0--10, keeping the residual connection. Block 11 receives no intervention.
\par\smallskip\noindent\visual{intervention-design}{\includegraphics[width=\linewidth]{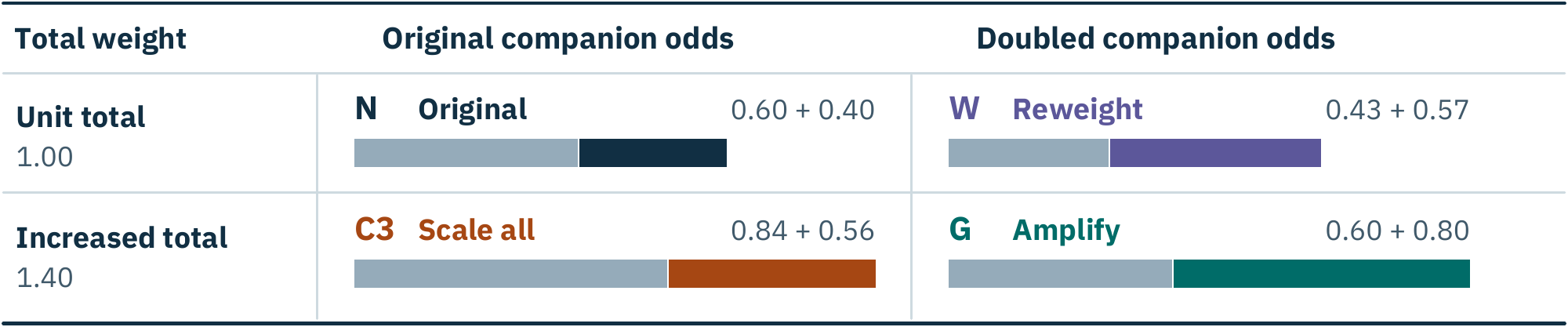}}\par\smallskip
\noindent The example uses $\alpha=0.6$. Light and dark segments represent target and companion weights, not measured activations. Starting from the native read $N=z$, G doubles companion contributions, C3 scales the whole read at native proportions and W doubles companion odds at unit total by adding $\log 2$ to both companion logits.
\[
 G=z+c,\qquad \C=(2-\alpha)z,\qquad W=(z+c)/(2-\alpha).
\]
At a fixed head input, G and C3 both assign total weight $2-\alpha$, while G and W double the companion odds. Thus $G-\C=(2-\alpha)(W-N)=\alpha[c-(1-\alpha)v]$. The match is local. Output norms can differ, and earlier edits can change the input, self weight and total weight at later heads.

\newpage
\subsection{One predictive gain, opposite intervention effects}\label{target}
We chose doubling among factors 1, 1.1, 1.5 and 2 on a separate delay task. Each pair shares drivers and innovations across tasks. The last 512 of 2,048 steps form the short history. We average lengths equally and resample pairs intact (16 conditions, Appendix~\ref{impl}). Write $S=R_N-R_G$, $C=R_N-R_{\C}$, $A=R_N-R_W$ and $\Delta$ for O minus L.

\plot{matched}{\visual{matched-effects}{\includegraphics[width=\linewidth]{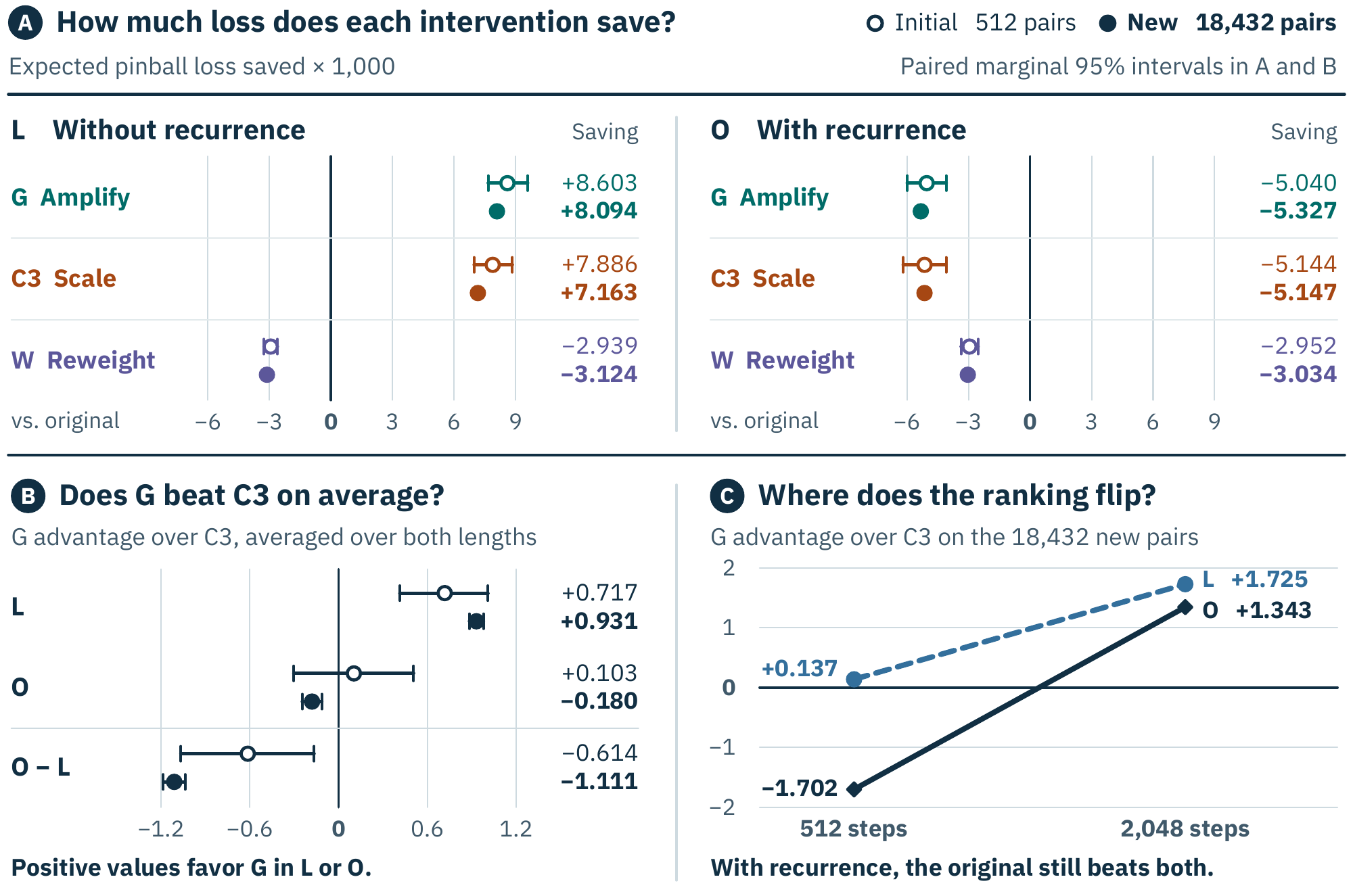}}}{\textbf{Scaling reproduces most of the reversal.} All panels use thousandths of expected pinball loss. A shows savings over N for G, C3 and W. B expands the scale for $B=R_{\C}-R_G$ and its change across tasks. Some intervals fit inside markers. C links the two lengths (Table~\ref{lengths}).}

On 512 pairs, G saved 2.90\% in L and cost 1.72\% in O. It closed 20.65\% of the remaining gap $R_N-R_1^*$ in L and widened it by 13.16\% in O, where $R_1^*=k\sqrt{0.68}$. On 18,432 fresh pairs at the same checkpoint, G saved 2.75\% in L and cost 1.83\% in O.

The approximate simultaneous 95\% limits support both signs in each study (Table~\ref{eights}). In thousandths of loss, the fresh data give $[-5.545,-5.115]$ for $S_{\rm O}$. Since $S_{\rm L}=S_{\rm O}-\Delta S$, the same limits imply a conservative range of $[7.56,8.63]$ for $S_{\rm L}$.

Scaling saves 2.43\% in L and costs 1.77\% in O on the new pairs. Since $B=S-C$, the ratio $\Delta C/\Delta S=1-\Delta B/\Delta S$ uses changes in absolute savings. With $\Delta C=-0.01302931$ initially and $-0.01231028$ on the new pairs it gives 95.50\% [92.19, 98.81] and 91.72\% [91.17, 92.27] (marginal 95\%). The ratio describes sensitivity to scale and has no causal interpretation.

\lead{What was tested?} For $M=R_W-R_{\C}$, $\Delta S$ and $\Delta M$ each have three nulls, $S_{\rm O}$ and $M_{\rm O}$ one each. All eight planned tests rejected after Holm adjustment in each sample. The range for $S_{\rm L}$ follows from the joint limits without an additional test.

\newpage
\lead{How close are the forecasts to the oracle?}\label{eta}
For the continuous target-only risk $R_0^*=k$ and the risk $R_1^*$ with both companions, put
\[
 \eta(f)=\frac{R_0^*-R(f)}{\pred}=1-\frac{R(f)-R_1^*}{\pred},
 \qquad 100[\eta(G)-\eta(N)]=100S/\pred .
\]
\tabstart
\begin{tabular*}{.96\linewidth}{@{\extracolsep{\fill}}lrrrr@{}}
\toprule
Task & Native $\eta(N)$ & Amplified $\eta(G)$ & Change (pp) & $100S/R_N$\\\midrule
L, no recurrence & 25.59\% & 40.55\% & $+14.95$ & $+2.75$\%\\
O, recurrence & 31.68\% & 21.84\% & $-9.84$ & $-1.83$\%\\
\bottomrule
\end{tabular*}\tabend
\captext{Descriptive comparison on 18,432 pairs, weighting lengths equally. Percentage-point changes use unrounded risks (Table~\ref{pairedrisks}). Only the last column divides by native risk.}

Both native point risks beat the continuous target-only optimum. Relative to this common benchmark, N does better precisely where amplification hurts. These are averages over histories. They do not predict which edit will help on the next one.

The reference is an optimum, not a run of Chronos-2 without companions. Model risks use the rounded-input score of Appendix~\ref{impl}. A score worse than $R_0^*$ gives $\eta<0$. The scale has no universal unit-interval restriction and measures neither information used nor causal contribution. It divides by the optimal gain, not the remaining gap to $R_1^*$.

\subsection{When does targeting the companions help?}\label{threeway}
On the new pairs (Figure~\ref{matched}B), G beats scaling in L by $0.00093113$ $[0.00088371,0.00097877]$. In O, scaling wins by just 0.062\% of original loss ($B=-0.00017954$ $[-0.00024572,-0.00011330]$). The paired change $\Delta B$ is $-0.00111067$ $[-0.00118491,-0.00103742]$. These secondary marginal 95\% intervals sit outside the eight planned comparisons. The earlier O interval allowed either ordering (Appendix~\ref{precision}). At unit total, W costs 1.06\% in L and 1.04\% in O. Averaged over lengths at the higher total, doubling the odds helps in L but still costs slightly more than C3 in O.

\tablemark{lengths}\tabstart
\begin{tabular*}{\linewidth}{@{\extracolsep{\fill}}lrrrrrrl@{}}
\toprule
Task & Steps & $A$ & $C$ & $S$ & $B$ & 95\% limits for $B$ & Best first\\\midrule
L & 512 & $-0.300$ & $7.937$ & $8.074$ & $0.137$ & $[0.067,0.207]$ & G, C3, N, W\\
L & 2,048 & $-5.947$ & $6.389$ & $8.114$ & $1.725$ & $[1.673,1.777]$ & G, C3, N, W\\
O & 512 & $-3.067$ & $-3.607$ & $-5.309$ & $-1.702$ & $[-1.799,-1.605]$ & N, W, C3, G\\
O & 2,048 & $-3.002$ & $-6.687$ & $-5.345$ & $1.343$ & $[1.273,1.413]$ & N, W, G, C3\\
\bottomrule
\end{tabular*}\tabend
\tabletext{Savings on 18,432 pairs in thousandths of expected pinball loss. $A=R_N-R_W$, $C=R_N-R_{\C}$, $S=R_N-R_G$ and $B=S-C$. Limits are paired and marginal.}

G beats C3 at both lengths in L. In O the ranking switches, yet the original forecast beats both each time. Averaging lengths gives the short-context order in both tasks. A retrospective Bonferroni check of all 36 pairwise rankings across tasks, lengths and their equal mixtures excludes zero in both streams (tail $0.025/36$, few draws in the smaller stream's tails).

\newpage
\lead{Why the ranking changes.}\label{decomp}
Does G improve or does C3 lose ground? After seeing the results, we compared lengths within each pair. For saving $X$ in task $t$, set $D_t(X)=X(t,2048)-X(t,512)$ and $J_X=D_{\rm O}(X)-D_{\rm L}(X)$. The O-minus-L gap in $B$ narrows from $-1.839$ [$-1.946,-1.731$] to $-0.383$ [$-0.463,-0.303$] thousandths. Its change $J_B=J_S-J_C$ is exploratory.
\par\smallskip\noindent\visual{paired-changes}{\includegraphics[width=\linewidth]{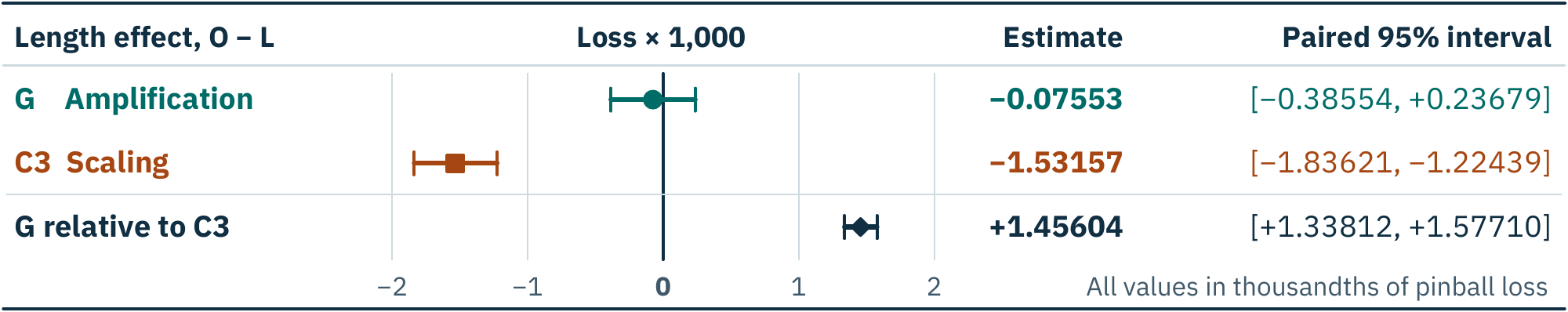}}\par\smallskip
\noindent In loss units, $J_S=-0.00007553$ and $J_C=-0.00153157$. Most of the shift comes from scaling losing more ground in O. The interval for G allows either sign. Equivalence remains untested. The marginal limits use 10,000 paired resamples without adjustment for selection. Positive covariance reduces $\mathrm{Var}(J_B)=\mathrm{Var}(J_S)+\mathrm{Var}(J_C)-2\mathrm{Cov}(J_S,J_C)$. We obtain $J_B=0.00145604$ $[0.00133812,0.00157710]$ (paired SE 0.00006116). With 100,000 resamples of the same observations its limits are $[0.00133571,0.00157546]$, with unchanged component conclusions.

For W, longer history changes saving by $-5.647$ [$-5.752,-5.546$] thousandths in L and $+0.065$ [$-0.042,0.175$] in O. Averaging over lengths nearly hides this difference, giving $\Delta A=0.089$ [$-0.002,0.181$] thousandths.

\lead{How much do the context weights matter?}\label{mixture}
Consider an externally fixed fraction $w$ of long histories under recurrence. The exploratory comparison in this population is
\[
 B(w)=(1-w)B_{\mathrm O,512}+wB_{\mathrm O,2048},\qquad
 w^*=\frac{-B_{\mathrm O,512}}{B_{\mathrm O,2048}-B_{\mathrm O,512}} .
\]
Equal weighting gives $B(0.5)=-0.00017954$. The estimated break-even share is $100w^*=55.9\%$. G leads above it and C3 below it. This estimate mixes two observed regimes. It gives no threshold at an intermediate length, adaptive rule or additional test. N has lower estimated loss throughout.

\subsection{Why a helpful direction can still lose}\label{port}
Doubling a weight need not double the response. On the initial 512 pairs we regress the median on a constant, the companion signal and own lag (a placebo lag in L). The ideal signal coefficient is one. In L doubling raises it from 0.193 [0.177, 0.209] to 0.399 [0.379, 0.418]. In O it falls from 0.714 [0.693, 0.736] to 0.654 [0.632, 0.676]. The intervals concern individual slopes. In O the original coefficient rises from 0.569 to 0.859 with length and pooled own loading is 0.959. After projecting the signal off the own lag, the change in slope is its residual's covariance with median displacement divided by residual variance. That covariance is negative in O.

\newpage
\lead{Direction and step size.}
For a quantile shift $d$, integrate the derivative of Equation~\eqref{eq:pin} along the step.
\[
\ell_\tau(q+d)-\ell_\tau(q)=d\{\Phi(z)-\tau\}
+d^2\int_0^1(1-u)\frac{\phi(z+ud/\sigma)}{\sigma}\,du .
\]
The second term is nonnegative. A helpful initial direction can be outweighed by the cost of a long step. In a selected 96-draw diagnostic, raising the multiplier by $1/64$ gave a saving per unit increase of $0.0037$ [$0.0008,0.0068$]. Doubling on those same draws raised loss by $0.0018$ [$0.0003,0.0032$]. Neither term in the identity is fixed by the oracle gain.

\lead{Other ways to change the sign.}
With independent irrelevant companions G costs 0.001906 in L and 0.002056 in O. In another nonrecurrent task 1,536 draws yield a gain of 0.02626 [0.02332, 0.02919] at 512 but a cost of 0.00179 [0.00054, 0.00303] at 2,048 (normal limits with $0.05/26$ per interval). Recurrence alone cannot predict when amplification helps.

On 96 previously examined draws, biasing keys on all rows at twelve sites after calibration on 32 separate draws cost 0.00857 and 0.01045 relative to G at 512 and 2,048 steps. This control differs from W in both scope and calibration.

\lead{Choosing before seeing the loss.}
Can a weak response identify where to amplify? At 512 steps we used 128 unmodified examples per model and task to decide, then 256 separate draws paired across all 20 combinations (Table~\ref{allmodels}). A gap in earlier loadings suggested amplifying for an upper loading limit at most 0.35 and keeping the original forecast for a lower limit at least 0.50 or an ambiguous case.

The rule selects G in 17 cases. In this separate short-context design Chronos-2 gains in both L tasks and on the delay task but loses in both O tasks. Timestral gains in L and loses on delay. Its two O estimates have opposite signs and neither is resolved. Toto loses on all four L and O tasks. Its negative delay estimate remains uncertain. TimesFM-3 has five positive estimates, with Holm support only for L at 0.40 and delay.

The rule avoids the two Chronos-2 recurrent losses and the Timestral delay loss. It always amplifies for Toto, costing 0.000407 on average. Chronos-2 changes group reads, Timestral edits before a gate, Toto changes a single variate operation and TimesFM-3 edits before normalization. Training, preprocessing and intervention sites vary together. Different significance decisions cannot establish a difference between architectures.

Across the 20 cases the rule saves 0.00070 [0.00047, 0.00092] against never amplifying and 0.00039 [0.00024, 0.00053] against always amplifying. Chronos-2 supplies $6.756/7.725=87.46\%$ of the latter point gain using rounded losses. Against amplifying in both nonrecurrent tasks and the delay task, the saving is only 0.00003449 $[-0.00007,0.00014]$ (0.00003445 from rounded values). The marginal 95\% interval leaves the ranking open. Sixteen of the 23 Holm tests reject, including two of the three pooled comparisons. Response helps against simple extremes here but offers no clear advantage over knowing the task.

\newpage

\subsection{Does restoring attention over time help?}\label{timing}

The loading rule leaves open which part of the computation matters. Could amplification hurt by moving attention to the wrong times? Following work on interchanging internal states \cite{geiger}, we restore the unmodified model's allocation over historical keys $\mathcal K$ for the first target forecast query in every head of temporal blocks 1--11. With original weights $u$ and amplified weights $w$, set $w'_i=u_i\sum_{j\in\mathcal K}w_j/\sum_{j\in\mathcal K}u_j$ on $\mathcal K$, leaving other weights, values, past mass and projection intact. The amplified receiver continues from this state.

This two-pass restoration T narrowed the cross-task gap by 0.004462 on the initial 512 draws. Installing G timing in N gave a cost contrast of 0.008217. A transfer prediction of median movement missed the 15\% relative squared-error requirement in L (56.02\% versus 4.10\% in O). We then tested gap reduction $A_T=\Delta(R_G-R_{\rm T})$ on two separate samples. We required 0.001364, about a tenth of the original gap.

\tablemark{rest}\tabstart
\begin{tabular*}{.99\linewidth}{@{\extracolsep{\fill}}lrrrrr@{}}
\toprule
Delays & $R_G-R_{\mathrm T}$ in L & In O & $A_T$ & Joint limits for $A_T$ & Gap closed\\\midrule
8, 16 &$-3.091$&$+1.762$&$4.854$&$[4.111,5.596]$&36.3\%\\
8, 24 &$-1.958$&$+1.854$&$3.812$&$[3.101,4.524]$&34.8\%\\\bottomrule
\end{tabular*}\tabend
\tabletext{Restoring the original timing raises loss without recurrence and lowers it with recurrence. Each row averages two views on 256 independent pairs. Savings over G are in thousandths of pinball loss. Percentages use the G gap in each new sample. Limits cover 18 comparisons (Appendix~\ref{timingapp}). Components are rounded separately.}

Both reductions clear the threshold, but higher loss in L contributes 63.7\% and 51.4\% of the narrowing. T still beats N in L and loses in O. Changing the reference reverses the sign of a component attributed to sensitivity across histories. At 512 alone both estimates miss the specified quarter-share margin (Appendix~\ref{timingapp}).

\section{Can older observations guide a choice?}\label{history}
A smaller gap need not mean a better forecast. Can the ranking change even with both forecasts fixed? We rescore the last 256 initial pairs at length 512, varying only the future mean's own-lag coefficient $p$ from 0 to 0.6. In thousandths of pinball loss G savings fall from 8.865 to 4.193 on L histories and from 16.168 to $-4.209$ on O histories. The model never sees $p$. The exploratory difference in changes is $-15.705$ (paired SE 1.560). O switches sign with no change in model output. At $p=0.6$ the signs still differ after approximate weighting toward common predictors of the future mean (Appendix~\ref{mem}). Comparing two stationary tasks alone cannot isolate what changed in the forecast.

\lead{Prediction and choice can come apart.} Older history can matter for choice even when the future is zero. Let a fair bit determine which forecast is zero and which is one. Seeing it saves half a unit of absolute loss. If the second forecast instead always equals two, changes in the first need never change the choice. Conversely, if the bit itself is the future but forecasts are two and three, perfect prediction of the bit cannot help choose.

\newpage
\lead{Changing the past at a fixed future law.}
In 4,096 separate exploratory draws, let the first letter give the law of the older 1,536 rows and the second the law of the recent 512. Unlike comparisons across history budgets \cite{dai}, we hold length fixed. The suffix stays identical within each recent law and the inputs to the future mean stay fixed throughout. At $p=0.6$ we predicted a G gain in LO, harm in OO and a change below $-0.001$ from LO to OO (planning threshold without recorded derivation).

Two of three predictions failed. Amplification (G) was expected to help in LO but increased loss by 0.006805 [0.006412, 0.007199]. The saving rose by 0.002693 [0.002262, 0.003125] from LO to OO. Only the predicted harm in OO held, at 0.004112 [0.003762, 0.004462]. The three paired $t$ intervals use 4,095 degrees of freedom and 0.05/3 per comparison.

\tablemark{planning}\par\smallskip\noindent\visual{earlier-history}{\includegraphics[width=\linewidth]{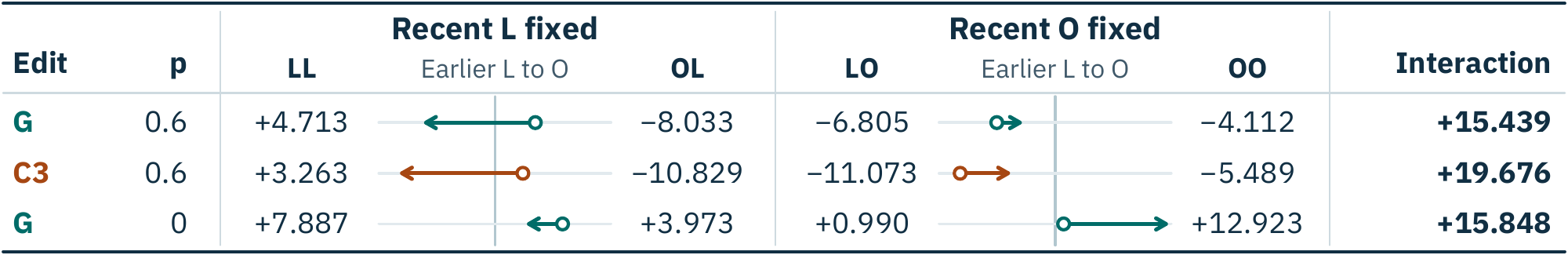}}\par\smallskip
\tabletext{Savings over N in thousandths of pinball loss on 4,096 draws. Arrows run from older L (open point) to older O at fixed recent history. Vertical lines mark zero. The exploratory interaction $OO-LO-OL+LL$ uses unrounded values.}

At $p=0.6$, switching older L to O cuts G saving by 0.012746 with recent L but raises it with recent O (Table~\ref{planning}). Scaling shows a larger interaction. At $p=0$ all four G savings are positive. Atypical joins, normalization and changes in N complicate attribution.

\lead{What is a switch worth?}\label{choice}
For this binary decision \cite{giles}, let $D_G$ be the integrable expected saving from G given full history. A chooser seeing only $\mathcal F$ uses G if $\E[D_G\mid\mathcal F]>0$ and N if negative. Even when both forecasts use full history, the cost of the restriction is
\begin{align}
 V(\mathcal F)&=\E[(D_G)_+]-\E\big[(\E[D_G\mid\mathcal F])_+\big] \nonumber\\
 &=\tfrac12\{\E|D_G|-\E|\E[D_G\mid\mathcal F]|\}=\E\min(a,d),\label{regret}
\end{align}
where $a=\E[(D_G)_+\mid\mathcal F]$ and $d=\E[(-D_G)_+\mid\mathcal F]$. The identities follow from $x_+=(x+|x|)/2$ and $a-(a-d)_+=\min(a,d)$. Regret is strictly positive exactly when, on a set of positive probability, both strict signs have positive conditional probability. Conditional Jensen gives nonincreasing regret under nested information. The mean signed saving stays fixed by iterated expectation.

With recent O, $p=0.6$ and normalization on the last 512 rows, conditional redraws of the first 1,024 rows changed the preferred forecast in 998 of 4,096 pairs. Forcing opposite older laws gave 1,445 switches in a separate comparison. Counts alone give no positive lower bound on value. Equally likely savings $\pm\varepsilon$ disagree half the time on independent draws yet cost only $\varepsilon/2$ to ignore.

For two independent conditional draws, we assign half the smaller absolute saving if the signs are opposite and zero otherwise. Near ties thus carry little weight. Clipping at $\pm0.010$ gives an exploratory simultaneous lower limit of about 0.00026260 for the value of history beyond 1,024 rows to an ideal chooser. This carries over to raw savings. The clipped gain from 512 to 1,024 can still be zero (upper limit about 0.0047374). We verified the sampler, replayed the inputs and rescored all 4,096 archived pairs (Appendix~\ref{bound}). The bound gives no learned rule.

\newpage

\subsection{Can a learned rule use the missing history?}\label{learned}
We fixed the analysis after the exploratory study and drew 18,432 independent roots. Each contains three histories with a common recent suffix and future law. Two histories (twins) have the same older law and independent conditional prefixes. The third uses the opposite older law. The weights in Figure~\ref{memory} balance the laws. Four actions on 55,296 histories yield 221,184 forecasts. Only the last 512 rows set the normalization for every action.

\plot{memory}{\visual{decision-memory}{\includegraphics[width=\linewidth]{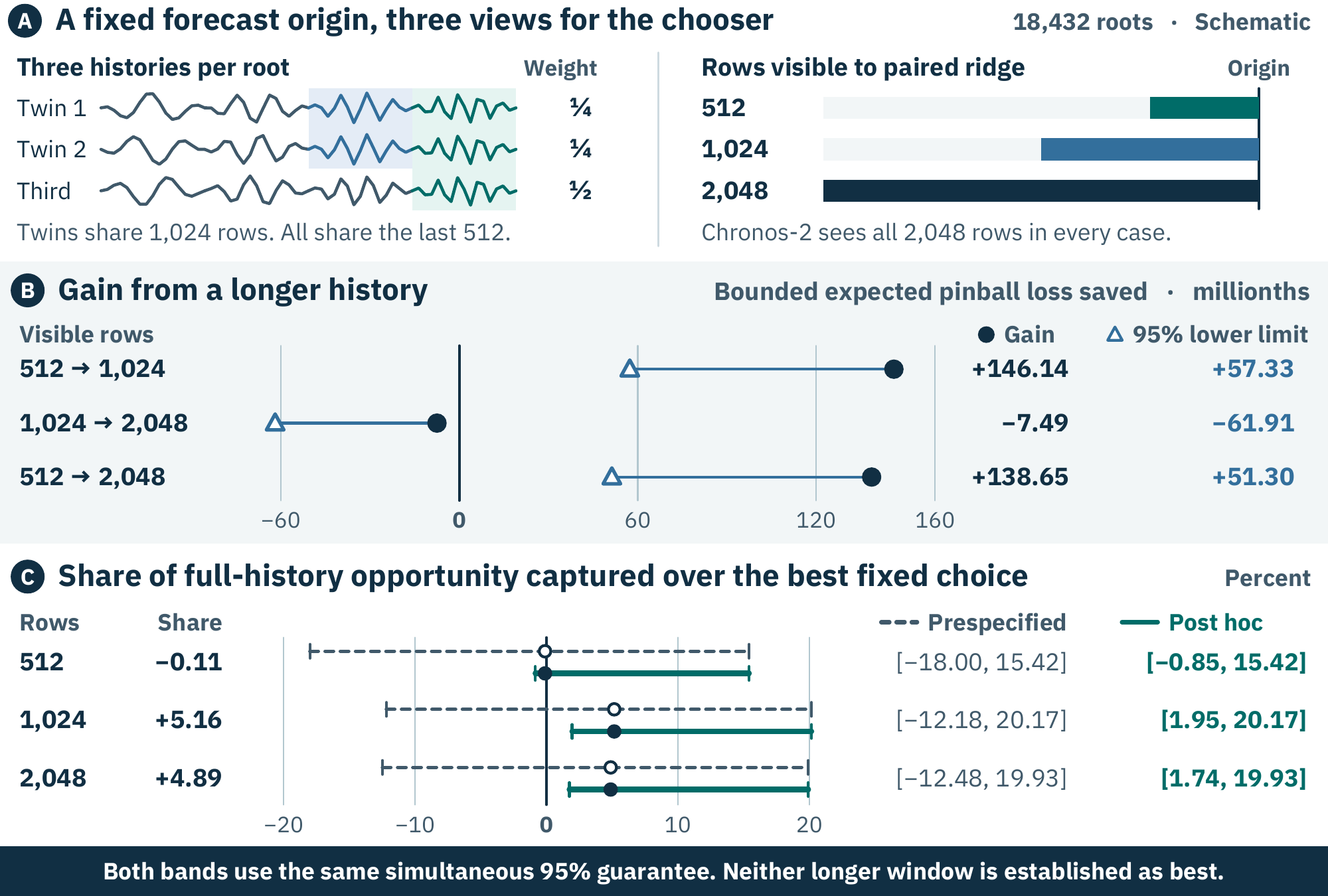}}}{\textbf{What can the chooser learn?} A shows schematic histories. Chronos-2 always sees 2,048 rows. B shows fitted gains after clipping each saving over N at $\pm0.010$. Triangles give simultaneous one-sided lower limits. C compares paired ridge with the best constant relative to a common full-history oracle. Dashed prespecified and solid post hoc intervals use the same simultaneous event. Limits round outwards.}

Paired ridge learns on the opposite half of the roots and selects the largest predicted clipped saving among N, G, C3 and W. At 512 rows it averages predictions for two environments. At 1,024 it infers which applies. At 2,048 it adds a correction learned from differences between twins. Only the first step and the direct comparison establish gains. We compare endpoints on each root before computing limits. The second step could help or hurt.

\lead{The value of an option.}
Always choosing W raises raw loss by 0.00152654. Yet at 1,024 rows adding W to N, G and C3 saves $144.76$ millionths on the bounded scale (lower limit $47.87$). Adding C3 to N and G gives $-2.1$ (lower $-33.5$). Offering W increases the first step by $144.84$ (lower $45.1$). The rule chooses W in $28.6\%$ of cases, up from $0.1\%$ (Table~\ref{menus}).
\newpage
\subsection{Does adaptation beat a single choice?}\label{fixedchoice}
N leads the constants on both scales (raw risk $0.286994$). The four-action oracle uses the conditional future law to choose separately for every full history. Its bounded gain over the best constant is $2775.3$ millionths $[2631.7,2922.0]$. This is the denominator at all three windows in Figure~\ref{memory}C.
\tabstart\begin{tabular*}{.90\linewidth}{@{\extracolsep{\fill}}lrrrr@{}}
\toprule Rows & Raw risk & Gain & Lower limit & Raw gap\\\midrule
$512$ & $0.286996$ & $-3.0$ & $-22.2$ & $-2.4$\\
$1,024$ & $0.286879$ & $143.2$ & $57.2$ & $115.0$\\
$2,048$ & $0.286889$ & $135.7$ & $51.0$ & $105.1$\\
\bottomrule\end{tabular*}\tabend
\captext{\textbf{Paired ridge against the best constant.} Raw risk in original units. Bounded gains and simultaneous lower limits in millionths. Raw gaps are descriptive savings in millionths against the observed raw leader.}
Paired ridge beats the best constant at both longer windows on the bounded criterion. At 1,024 its raw saving is just $0.040\%$ of native risk. All prespecified capture intervals include zero. Using the paired gain on the same event raises the lower endpoints to $1.95\%$ and $1.74\%$ at the longer windows (post hoc, Appendix~\ref{oracleproof}). Neither window is established as best. Table~\ref{same} separates missing information from errors in using what is visible.

\lead{What remains available?}
For N versus G, 4,635 of 18,432 twin pairs switch. The ideal value beyond 1,024 rows has lower limit $311.3$ millionths, above the earlier exploratory $262.60$. For four actions the ideal gain intervals in Figure~\ref{memory}B's comparison order are $[0,2436.9]$, $[429.5,2778.0]$ and $[1130.6,2917.5]$ millionths. The corresponding raw fitted gains are $117.4,-10.0,107.5$. Retaining full-rule choices instead of swapping between twins yields $20.9$ bounded millionths (lower $-37.0$). Thus the oldest rows have ideal value even though the value of matching choices to prefixes remains uncertain.

\lead{How competitive is paired ridge?}
\tabstart\setlength{\tabcolsep}{4pt}\begin{tabular*}{\linewidth}{@{\extracolsep{\fill}}llrr@{}}
\toprule Rows & Leading alternative & Gain & Interval\\\midrule
$512$ & Boosting+ & $-8.0$ & $[-55.6, 36.9]$\\
$1,024$ & Boosting+ & $-94.5$ & $[-190.6, 2.0]$\\
$2,048$ & Boosting+ & $-95.5$ & $[-192.7, 2.1]$\\
\bottomrule\end{tabular*}\tabend
\captext{Paired ridge minus the best of five alternatives across both folds, in millionths of clipped saving. We minimize the lower and upper endpoints separately across the five paired comparisons.}
Boosting with extra features (Boosting+) leads at every window, yet all 15 paired intervals include zero. Equality does not follow. Both boosting rules and randomized trees also beat the best constant at both longer windows. These three and paired ridge establish the first and direct gains. None of the six establishes the second (Figure~\ref{methods} and Tables~\ref{steps}--\ref{other}). Tables~\ref{move1}--\ref{move3} show which changes of action contribute to each gain.
\newpage

\section{Which forecast wins after adjustment?}\label{field}
Selection leaves the chosen forecast intact. In practice a user can also fit a correction to each candidate. Does the ranking survive equal opportunities for correction? On the original 512 matched pairs, fitting four coefficients on the first half and evaluating on the second changes the recurrent G advantage over C3 from $+0.000047$ to $-0.001290$. Yet G still costs 0.003446 against N, down from 0.004069. This retrospective split reuses the initial sample.

\lead{Comparing forecasts on observed temperatures.}\label{usmain}
We forecast from 512 hourly readings through origin $T$, running Chronos-2 in single precision one case at a time. We sort nine deciles within lead and evaluate the first eight of 32 forecast hours for soil temperature at 10 cm. With station interdecile range $s_i$, scaled twice pinball loss is
\[
 L_{i,T}=\frac{2}{72s_i}\sum_{h=1}^8\sum_\tau\rho_\tau(y_{T+h}-q_{h,\tau}).
\]
Unlike the Gaussian calculation this uses realized outcomes. A small range gives a large weight to changes in the score.

At 83 US stations, surface temperature and solar radiation reduced loss by 8.36\% [7.05, 9.64] against the target alone and 8.42\% [7.25, 9.56] against shifting both companions back 28 days. We sampled 3,984 origins with equal station-season weights. Both gains cleared 2\%, but the estimated cost of G against aligned N, 1.83\% $[-0.30,4.08]$, failed to establish the required cost above 1\%. The joint prediction remains unresolved. The limits use three design standard errors. The thresholds are study choices without an established economic interpretation. The recurrent Gaussian cost also rounds to 1.83\% but uses a different score and reference risk. Restoring timing after G added 3.94\% [3.22, 4.67] of original loss in an exploratory comparison.

\lead{Giving each forecast the same fitting opportunity.}
For each operation and lead define median $m$, latest target $x$, history mean $\bar y$, station scale $s$, and

\[
 u=(m-x)/s,\quad v=(\bar y-m)/s,\quad w_\tau=(q_\tau-m)/s,\quad t=(y-m)/s .
\]
The two location designs are $D_0=(1,u)$ and $D_1=(1,u,v)$. The fitted forecast is
\begin{equation}
 \widehat q_\tau=m+s(D_j\widehat\beta+\widehat\lambda w_\tau).
\end{equation}
We first fit $t$ on $D_0$ by least squares (LS), then choose the nonnegative width coefficient $\widehat\lambda$ minimizing exact pinball loss with that location. We keep this width within each operation and lead across all four fits. We refit location either by LS or by minimizing the sum of $\sqrt{e_\tau^2+0.001^2}+(1-2\tau)e_\tau$, where $e_\tau=D_j\beta+\widehat\lambda w_\tau-t$. Evaluation always uses unsmoothed loss. Identical fitting opportunities allow coefficients to differ.

On 620 later US origins at 85 sites G costs 7.78\% as issued. Its point savings without and with the mean are $-0.41$\% and 3.97\% under LS, $+0.41$\% and 4.35\% under smooth fitting. Here smooth fitting already slightly favors G without the mean. These exploratory fits reuse previously examined origins. They cannot establish a seasonal adjustment effect. On a 364-day shifted subset G still loses with the mean (Appendix~\ref{us}).

\newpage
\subsection{Does the history mean change the ranking in Germany?}\label{ger}
In this retrospective study the companions are temperature at 5 cm and incident solar radiation \cite{dwd1,dwd2}. At 21 stations January--February 2026 sets the target scale. We fit on 672 origins in March--June. July separates fitting from 3,353 August--November evaluations. The 84 station-month strata receive equal weight within each phase. We retain two stations with ranges below $1\,^\circ$C.

The short design $D_0$ ties the coefficients of the median and last target. Adding $(\bar y-m)/s$ relaxes that constraint. Even a constant feature in place of $\bar y$ could free the median coefficient. For a fixed objective define the risk reduction $B_e=R_e(0)-R_e(1)$ from adding the mean, and the change in saving over N,

\begin{equation}\label{change}
 H_e=S_e(1)-S_e(0)=B_e-B_N .
\end{equation}

Unlike Equation~\eqref{recover}, this starts with an adjusted forecast. We required positive $H_G$ under both objectives and tested scaling separately. A reversal requires paired evidence of harm as issued and benefit after matched adjustment. A stronger secondary criterion requires both effects to exceed 2\% of their reference risks. This threshold has no fixed economic meaning.

\plot{german}{\visual{german-sensitivity}{\includegraphics[width=\linewidth]{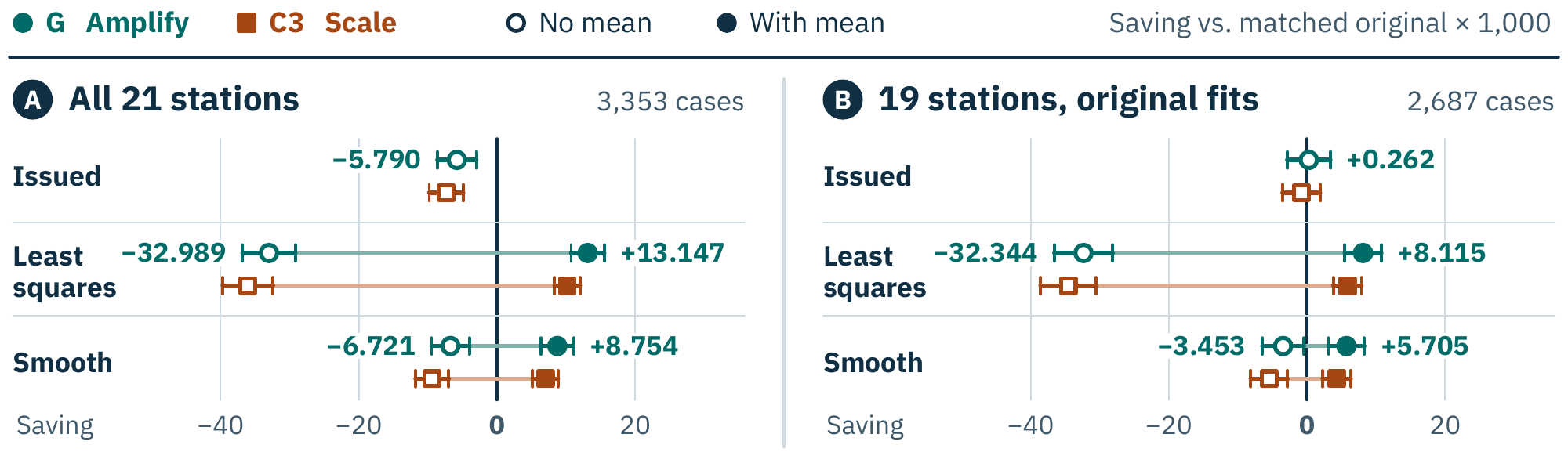}}}{\textbf{The adjusted gain survives two exclusions.} Each point compares an intervention with N under the same rule. Both panels keep the original fits. Lines link fits without and with the history mean. G labels give savings in thousandths of scaled twice pinball loss. Whiskers extend five paired design standard errors each way. The issued G interval spans zero on 19 stations.}

As issued, G raises loss by 2.737\% [1.654, 3.845]. Without the mean it costs 15.40\% under least squares and 3.16\% under smooth fitting. With the mean it saves 6.031\% [5.215, 6.829] and 4.134\% [3.291, 4.959], respectively. Scaling raises issued loss by 3.462\% and then saves 4.671\% and 3.313\%. Only scaling meets the stronger criterion. For G, excess harm above 2\% as issued is $0.001559$ [$-0.000741,0.003859$] in loss units, leaving this criterion unresolved.

The issued ranking depends on the stations and scale. The retrospective limits in Figure~\ref{german} differ from the original tests. In unscaled units neither issued difference excludes zero even on all 21 sites (Appendix~\ref{baselines}).

Every individual station deletion leaves issued G behind and smooth G with the mean ahead. Issued G leads in September and October and smooth G without the mean leads in September. Monthly comparisons are descriptive and some fail concentration checks.

\newpage
\subsection{Does amplification benefit more than scaling?}\label{adjusted}

\tablemark{four}\tabstart
\begin{tabular*}{\linewidth}{@{\extracolsep{\fill}}llrrrr@{}}
\toprule
Fit & Method & $B_N$ & $B_e$ & $H_e$ & Paired limits for $H_e$\\\midrule
LS&G&$-0.003794$&0.042341&0.046135&[0.043980, 0.048291]\\
LS&C3&$-0.003794$&0.042427&0.046221&[0.044120, 0.048322]\\
Smooth&G&0.000715&0.016190&0.015475&[0.014546, 0.016404]\\
Smooth&C3&0.000715&0.017095&0.016380&[0.015387, 0.017373]\\\bottomrule
\end{tabular*}\tabend
\tabletext{Reduction in scaled twice pinball loss from adding the mean at 21 stations. $H_e$ compares that reduction with the original model's. Limits use three design standard errors conditional on the fitted rules. Secondary limits use four, with Fieller inversion for ratios (Appendix~\ref{sampling}).}

Table~\ref{four} separates improvement from final rank. Both interventions gain more than N from the mean. Yet 70.5\% of G's LS improvement offsets the 0.029859 damage from fitting without it. Under smooth fitting the change in saving from issuance to adjustment with the mean is 0.014544, distinct from $H_G$ and the final saving of 0.008754.

Our criterion for a selective advantage required G to recover more than C3 and finish ahead under each objective. The final C3 minus G loss equals the initial gap without the mean plus $H_G-H_{\C}$. Under smooth fitting C3 closes 0.000905 of a 0.002644 deficit ($H_G-H_{\C}$ limits $[-0.001113,-0.000697]$). Under LS the change is $-0.000086$ $[-0.000357,0.000186]$. G still wins by 0.002963 [0.002355, 0.003572] under LS and 0.001739 [0.001165, 0.002313] under smooth fitting (1.43\% and 0.85\% of C3, both upper limits below 2\%). Selective recovery fails. So does dominance over objective choice. Moving from LS to smooth without the mean gains 0.026268 for G and 0.026673 for C3, exceeding both smooth mean effects.

\lead{Sensitivity to two stations.}\label{trim}
After seeing the full results we excluded stations with ranges 0.2 and 0.5 degrees. We retained the original fits or refit on 608 earlier records, scoring both on 2,687 origins across 76 station-months (five-SE limits). Issued G saves 0.000262 $[-0.002856,0.003380]$ or 0.26\% $[-2.98,3.33]$. C3 costs 0.000827 with limits spanning zero. Both still trail without the mean in point estimates, though refitted smooth G's upper saving limit reaches 0.000079.

With the mean G saves 7.84\% (LS) and 5.70\% [3.23, 8.02] (smooth) with fixed fits, then 6.18\% and 6.17\% [3.62, 8.57] after refitting. All four lower limits exceed 2\%, as do those for C3. The smooth percentage rises on exclusion even as the absolute saving falls because reference loss falls faster. Refitting supplies no clear additional smooth gain (Appendix~\ref{sampling}).

In thousandths, fixed-fit smooth savings are 5.705 for G and 4.298 for C3, then 6.172 and 4.671 refitted. At fixed fits G finishes 1.408 [0.614, 2.201] ahead although scaling recovers 0.610 [0.323, 0.897] more. Refitting reduces LS $H_G$ by 24.887 [22.444, 27.330], from 40.460 to 15.573. Smooth $H_G$ changes by only 0.057 $[-0.340,0.454]$ from 9.159 to 9.216. All use the same later outcomes. The exclusions remove 64 fitting and 666 evaluation origins. We chose the exclusions retrospectively and set the five-SE rule before reanalysis.

\newpage
\subsection{Which alternative is actually available?}\label{switch}

Switching from the original forecast as issued to smooth G with the mean saves 4.05\% [2.93, 5.13] on all 21 stations. This changes both the intervention and the output rule. The 4.13\% comparison holds the fitting opportunity fixed. Smooth adjustment with the mean increases the original model's risk by 0.000189. In unscaled twice-pinball units the switch reduces loss from 0.4245 to 0.4080~$^\circ$C. This is a quantile score. It does not measure a change in mean temperature.

Against simple persistence the original forecast already supplies 98.86\% of the reduction achieved by adjusted G. Against calibrated persistence the share is 98.61\%. These benchmarks use at most 32 earlier labels per station and lead. They leave superiority to strong local systems untested (Appendix~\ref{baselines}).

\lead{Could other corrections close the gap?}\label{alternatives}
Replacing the mean by the target 24 hours earlier holds feature count fixed. G then costs 13.125\% under LS and 3.094\% under smooth fitting. Returning to the mean increases saving by 0.041390 and 0.015382. Both interventions pass separate 2\% tests for own improvement, increased saving and final saving with the mean under both objectives on the original panel.

Sharing four coefficients across leads saves 4.051\% [3.193, 4.892] for G against equally adjusted N. Joint fitting by lead saves 4.560\% [3.718, 5.386]. Scaling saves 3.300\% and 3.661\%. Allowing nine corrections in hindsight leaves little advantage over the best scaling rule. A richer correction to N might close the gap. Transferred US joint fits give G 4.056\% [3.221, 4.879] over N with its own US fit. This retrospective comparison reuses German outcomes. Different sensors and overlapping calendars preclude a country effect or independent replication.

\lead{What the comparison identifies.}
The adjusted advantage answers a question about two fitted forecasting procedures on the same evaluation cases. It includes the consequences of changing both location and spread. It cannot tell us whether the companion observations reveal a physical process missing from the original forecast. Even a gain from including the mean need not come from its predictive content alone, because its inclusion also relaxes a coefficient restriction.

For a forecasting service the relevant alternative depends on what can be changed. If the incumbent must remain as issued, the switch comparison measures the combined effect of two changes. If both forecasts can be refitted, the matched comparison credits the incumbent with the same opportunity. The two percentages are close in this panel because the adjustment changes N little on average. They need not be close elsewhere.

\newpage
\section{Discussion}\label{discuss}
A useful companion can improve a forecast when introduced and make it worse when amplified. The oracle measures how much uncertainty the input removes. For a fitted forecaster, the starting error, the direction of the change and its size also matter. Even when a small increase helps, a doubling can go too far.

\lead{What does targeting add?}
Scaling the whole read while preserving its proportions reproduces most of the contrast between the two Gaussian tasks. Doubling companion odds at unit total increases loss in both. The relation among these operations is algebraic at a common head input. Across layers, the input to each subsequent calculation can itself change. The ratio measures the size of a control effect and cannot identify a causal pathway.

\lead{Which alternative would the user replace?}
Under recurrence on longer histories, a comparison restricted to G and C3 favors G. Most of the relative shift comes from C3 losing ground against the native forecast. N beats both at both lengths. Restoring timing offers a second warning. It narrows the gap partly by damaging the favorable case. A smaller gap alone cannot justify adopting the change.

\lead{When can an inferior option help?}
An action that loses on average can still pay in the cases where a chooser selects it. W illustrates this distinction. Offering W accounts for nearly all the first gain from longer history. The next increment leaves a gap between information available and information used. A shorter rule incurs both the cost of inaccessible history and the cost of imperfect decisions given what it sees. At full visibility only the latter remains. Each step changes the fitted procedure as well as its information. Neither identifies a return per observation. Even the oracle must choose among four forecasts.

\lead{Scope.}
The matched test covers one checkpoint, eight leads and two lengths. The chooser exploits known simulation structure. In Germany the issued ranking depends on the stations. With smooth adjustment C3 recovers more from adding the mean, yet G finishes ahead. The comparisons condition on fitted rules and the sampled frame. Delays, revisions, seasonal changes or missing values could change the decision.

\subsection{Conclusion}
Evaluate a proposed edit against what a user would otherwise do. Specify the population, history lengths and error costs in advance. Keep the native forecast and a control matched in total weight. Compare paired losses within length before averaging with deployment weights. Test a learned choice on held-out cases against the best constant action, accounting for input and forecast costs. Give each candidate the same opportunity for adjustment and report both rankings. The decisive comparison is between complete procedures available at the time of the forecast.
\clearpage

\pdfbookmark[1]{References}{references}
\newcommand{\arx}[1]{\href{https://arxiv.org/abs/#1}{arXiv:#1}}

\clearpage
\appendix
\newcommand{\guideentry}[1]{%
  \noindent\hyperref[#1]{\makebox[1.65em][l]{\textbf{\ref*{#1}}}\nameref*{#1}}%
  \enspace{\color{ink!45}\dotfill}\enspace\hyperref[#1]{\makebox[1.5em][r]{\pageref*{#1}}}\par}
\newcommand{\backguide}{\noindent{\small\hyperref[appguide]{Back to appendix contents}}\par}
\phantomsection\label{appguide}\addcontentsline{toc}{section}{Appendix contents}
\noindent{\Large\bfseries\color{ink}Appendix contents\par}
\medskip
\begingroup\setlength{\parskip}{1.2pt}
\guideentry{impl}
\guideentry{probes}
\guideentry{conditional}
\guideentry{weather}
\guideentry{decisionproof}
\guideentry{selectors}
\endgroup
\section{Matched comparisons and checkpoints}\label{impl}\backguide
\label{tests}
We repeated the G versus C3 comparison on 18,432 fresh pairs with the same model and tests. Exact replay was unavailable. We had selected recurrence from four values to approximate an earlier reduction in conditional target SD.

\lead{Coupling and scoring.}
Start eight stationary chains independently in $N(0,1/(1-a^2))$, independent of unused drivers. Share Gaussian drivers and innovations across laws. Independently round two targets and two shared sources to ticks $w$ with probability $(1-|y-w|/\delta)_+$ given $y$, $\delta=2^{-16}$. The short history uses the last 512 displayed rows. We score at displayed predictors with $\sigma=\sqrt{0.68}$. Exact conditioning mixes latent means. Under common future noise and own coefficient $p$, shifts are at most $(|p|+0.8)\delta$, also a pinball bound by Lipschitz continuity. Unit own-only variance is a reference convention.

Chronos-2 processes the target and past $X,Z$ with per-series normalization, inverse hyperbolic sine, masks, projection and inverse transform. We request two patches (32 steps), sort restored deciles by lead and weight all 72 scores at leads 1--8 equally. Laws and future drivers are hidden. Single-precision checks covered grouped versus individual forecasts, group order and the identity edit. We checked $18{,}432\times16=294{,}912$ records, rescored a fixture and reproduced both resampling streams from existing forecasts.

\lead{Eight tests per study.}
A separate 128-draw L study gave $S=0.00757$, $M=R_W-R_{\C}=0.009927$. We used half each as symmetric margins on changes. Every estimate falls below its nulls.
\tablemark{eights}\tabstart
\begin{tabular*}{\linewidth}{@{\extracolsep{\fill}}lrrr@{}}
\toprule
Contrast & Nulls & 512 pairs & 18,432 pairs\\\midrule
$\Delta S$ & $0,\pm3.785$ & $-13.643\ [-15.514,-11.802]$ & $-13.421\ [-13.738,-13.106]$\\
$\Delta M$ & $0,\pm4.9635$ & $-13.016\ [-15.278,-10.869]$ & $-12.400\ [-12.758,-12.043]$\\
$S_{\rm O}$ & $0$ & $-5.040\ [-6.429,-3.754]$ & $-5.327\ [-5.545,-5.115]$\\
$M_{\rm O}$ & $0$ & $-2.191\ [-3.778,-0.528]$ & $-2.113\ [-2.359,-1.863]$\\
\bottomrule
\end{tabular*}\tabend
\tabletext{Estimates and simultaneous 95\% limits in thousandths of expected pinball loss. Each study uses Bonferroni tails of $0.05/16$ and eight two-sided Holm tests.}

\lead{Both signs.}
If $S_{\rm O}\in[a,b]$ and $\Delta S\in[c,d]$ jointly, then $S_{\rm L}\in[a-d,b-c]$. Rounding outward gives $[5.37,11.76]$ and $[7.56,8.63]$ in table units, each under its own study's simultaneous coverage. The first interval for $\Delta S$ was 5.87 times as wide as the second.
\newpage
\subsection{Precision, secondary comparisons and compatibility}\label{precision}

Resample $n$ intact units 10,000 times with replacement. Keep lengths, conditions and queries paired. Use ordinary percentiles for delay tests. For the 32-block length, matched, unit-variance, four-model, earlier-history and gate studies, scale deviations about the estimate by $\sqrt{n/(n-1)}\,t_{n-1,0.975}/\Phi^{-1}(0.975)$ first (Cornish--Fisher approximation). Count $c_\pm$ of $D$ draws at or beyond the null in each tail, excluding the original estimate. Apply Holm within family to $\min(1,2(1+\min(c_-,c_+))/(D+1))$. For $\Delta S=0$ both adjusted values round to 0.0016.

\tablemark{pairedrisks}\tabstart
\begin{tabular*}{\linewidth}{@{\extracolsep{\fill}}rlrrrrr@{}}
\toprule
Pairs & Task & N & W & C3 & G & $100 S/R_N$\\\midrule
512 & L & $0.2961935$ & $0.2991322$ & $0.2883078$ & $0.2875908$ & $2.90$\\
512 & O & $0.2928407$ & $0.2957930$ & $0.2979843$ & $0.2978810$ & $-1.72$\\
18,432 & L & $0.2948049$ & $0.2979286$ & $0.2876420$ & $0.2867109$ & $2.75$\\
18,432 & O & $0.2915097$ & $0.2945439$ & $0.2966570$ & $0.2968366$ & $-1.83$\\
\bottomrule
\end{tabular*}\tabend
\tabletext{Mean expected pinball loss over eight leads, nine deciles and two equally weighted lengths. Lower is better. The last column gives the percentage reduction relative to the original forecast in that row.}

In Table~\ref{eights} the first seven unadjusted $p$-values initially round to 0.0002, the last to 0.0004. The repeat has no opposite-tail draw. With 100,000 draws its Holm values reach 0.00016 by resolution. Both streams reject 8/8 per sample, 5/5 for unit variance and 16/23 across models. Compute $\Delta C/\Delta S$ from jointly expanded contrasts within each resample, withholding limits for a sign change or denominator within $10^{-12}$ of zero.

\lead{Paired uncertainty beyond the planned tests.}
Here losses are in thousandths with marginal 95\% limits unless indicated. Initially $B_{\rm L}=0.71703$ [0.41349, 1.00963], $B_{\rm O}=0.10327$ $[-0.30309,0.50710]$ and $\Delta B=-0.61376$ $[-1.06590,-0.16563]$. The O interval contains the new estimate and is 6.12 times as wide. The new retrospective joint check (tails $0.025/3$) gives [0.8735, 0.9891], $[-0.2600,-0.0989]$ and $[-1.2002,-1.0222]$ respectively. Both streams agree on signs.

The change in the effect of reweighting at higher total, $I=B-A$, was 3.6557 [3.2189, 4.0857] in L and 3.0555 [2.6869, 3.4288] in O. On new pairs it is 4.0548 [3.9814, 4.1285] and 2.8547 [2.7944, 2.9141]. The paired intervals retain covariance. Reversing a difference also reverses its interval endpoints before negation. Longer history changes $S$ by 0.040 $[-0.211,0.287]$ and $-0.035$ $[-0.241,0.170]$, and $C$ by $-1.548$ $[-1.793,-1.301]$ and $-3.080$ $[-3.274,-2.889]$ respectively.

\lead{Do differences in marginal variance suffice?}
In the initial study, in units of $10^{-3}$, $S$ was 8.331 and $-5.249$ at length 512 and 8.874 and $-4.832$ at 2,048, with pooled marginal limits [7.665, 9.592] and $[-5.990,-4.084]$. In a separate study of 512 pairs at unit target variance the optimal gain becomes $k(\sqrt{1-a^2}-\sqrt{1-a^2-2\beta^2})$. For loadings $\beta=0.40,0.32$, pooled savings in thousandths were 8.343 and 4.692 in L and $-4.936$ and $-4.100$ in O. All four signs passed Holm. Divide savings by their respective optimal gains. The resulting O-minus-L change at 0.40 less that at 0.32 gives $+0.012708$ (fifth Holm $p=0.0256$, Bonferroni limits $[-0.002171,0.027253]$).

\lead{Do the magnitudes disagree?}
Assume independent studies and combine the earlier marginal interval width divided by 3.92 in quadrature with the new paired SE. We cannot verify independence or recover exact earlier variances. In thousandths, new minus initial is 0.222 $[-1.127,1.571]$ for $\Delta S$, $-0.283$ $[-0.693,0.128]$ for $B_{\rm O}$ and $-0.497$ $[-0.953,-0.041]$ for $\Delta B$. Allowing for three comparisons gives $[-1.054,0.060]$ for the last. We infer neither clear conflict nor equivalence.

\newpage
\subsection{How far do the results extend across models?}\label{screenapp}
Table~\ref{allmodels} uses one short context. The first four tasks cross absence (L) or presence (O) of recurrence with two loadings at unit target variance. The delay task averages the linked delays in Appendix~\ref{probes}, using independent earlier histories with the second reversed, one common patch and positive orientation.

The Timestral-209M \cite{timestral} operation changes the cross-series output before the gate in both passes. TimesFM-3 \cite{timesfm} changes variate updates 0--18 before post-normalization. Toto 2.0-313M \cite{toto} uses a single variate operation.

\tablemark{allmodels}\tabstart
\begin{tabular*}{.95\linewidth}{@{\extracolsep{\fill}}llrrr@{}}
\toprule
Checkpoint & Condition & Saving & Marginal 95\% & Holm $p$\\\midrule
Chronos-2 & L 0.40 & $+7.312$ & $[5.306, 9.363]$ & 0.0046\\
 & L 0.32 & $+2.126$ & $[0.834, 3.427]$ & 0.0300\\
 & O 0.40 & $-3.402$ & $[-4.967, -1.790]$ & 0.0046\\
 & O 0.32 & $-3.354$ & $[-4.745, -1.977]$ & 0.0046\\
 & Delay & $+1.922$ & $[1.585, 2.278]$ & 0.0046\\
Timestral & L 0.40 & $+1.929$ & $[0.902, 3.008]$ & 0.0048\\
 & L 0.32 & $+0.795$ & $[0.390, 1.225]$ & 0.0046\\
 & O 0.40 & $+0.513$ & $[-0.477, 1.599]$ & 1.0000\\
 & O 0.32 & $-0.055$ & $[-0.672, 0.562]$ & 1.0000\\
 & Delay & $-0.969$ & $[-1.361, -0.582]$ & 0.0046\\
Toto & L 0.40 & $-0.244$ & $[-0.358, -0.131]$ & 0.0046\\
 & L 0.32 & $-0.216$ & $[-0.309, -0.123]$ & 0.0046\\
 & O 0.40 & $-0.759$ & $[-1.191, -0.332]$ & 0.0088\\
 & O 0.32 & $-0.713$ & $[-1.071, -0.348]$ & 0.0046\\
 & Delay & $-0.103$ & $[-0.273, 0.103]$ & 1.0000\\
TimesFM-3 & L 0.40 & $+0.301$ & $[0.094, 0.501]$ & 0.0416\\
 & L 0.32 & $+0.133$ & $[-0.006, 0.266]$ & 0.4186\\
 & O 0.40 & $+0.408$ & $[-0.162, 1.009]$ & 1.0000\\
 & O 0.32 & $+0.326$ & $[-0.184, 0.850]$ & 1.0000\\
 & Delay & $+0.321$ & $[0.103, 0.544]$ & 0.0396\\
\bottomrule
\end{tabular*}\tabend
\tabletext{Original minus amplified expected pinball loss in thousandths at length 512. The 23 Holm tests include the three pooled policy contrasts in Section~\ref{port}. For Chronos-2 at L 0.32 and TimesFM-3 at L 0.40 and on the delay task, Holm rejected even though Bonferroni intervals included zero. This does not test differences between models.}

Chronos-2 gains in both L tasks and loses in both O tasks. Timestral also gains in L but its recurrent effects remain uncertain. It loses on the delay task. Toto loses on all four standardized tasks. The delay comparison there remains unresolved. Only the two Chronos-2 recurrent cases and Timestral delay kept N under the response rule. Each contributes zero saving against never amplifying. All 20 estimates share the same 256 test draws. Holm tests use a 5\% threshold.

\newpage
\section{Model response and temporal allocation}\label{probes}\backguide
\lead{A controlled change of delay.}
For independent Gaussian white noises $A,\eta$ of variances $1,1/2$, set $C_t=(A_{t+d}+A_{t+d-3})/2+\eta_t$ and $B_t=A_t-C_t$, for $d=1,2$. We predict $A$ given $(A,B,C)$. For $h\le d$ the observed $C_{T+h-d}-A_{T+h-3}/2$ is half a future target plus noise. Gaussian projection multiplies it by $2/3$ and leaves variance $2/3$. For later leads the mean is zero with variance one. In the reference based on the last 16 observations, the eight-lead mean's sensitivities to the previous and latest $C$ values are $(0,1)/12$ and $(1,1)/12$.

Pair each 480-step delay-one record with its reversal. This exchanges offsets $\{1,-2\}$ and $\{-1,2\}$, giving delay two. Append identical 32-step queries with two centers drawn from the normalized geometric mean of patch densities. We vary the last two $C$ coordinates over four corners with half-width $6554\cdot 2^{-16}$, fixing $A$ and recomputing $B$. Average parallel edge slopes for each coordinate of the response, using the mean forecast over deciles and eight leads. We average log vector length across signs, queries and histories, using a numerical floor of $10^{-12}$. To average rotations we represent each angle $\theta$ by $e^{i\theta}$ and take the argument of the mean. Positive angles point toward the earlier value.

On the 96 test blocks geometric sizes are 0.08685, 0.01765 and 0.03049 for Timestral (first pass), Chronos-2 and TimesFM-3. Toto lacked complete test results. On the separate 32 exploratory blocks skill was 0.678, 0.130, 0.074 and 0.006 for these models and Toto respectively. These blocks add no precision. Relative distance divides Euclidean error by reference length. Excess loss is relative to the presenting law's optimum. Discrimination subtracts presenting-law loss from other-law loss for the same forecast.

\tablemark{eightnative}\tabstart
\begin{tabular*}{.97\linewidth}{@{\extracolsep{\fill}}llrr@{}}
\toprule Models & Contrast & Estimate & Marginal 95\%\\\midrule
C minus F & Turn (degrees) & $+26.4761$ & $[24.5422, 28.4530]$ \\
T minus F & Turn (degrees) & $+30.5040$ & $[27.6315, 33.4495]$ \\
T minus C & Log size & $+1.5934$ & $[1.5098, 1.6751]$ \\
T minus C & Relative distance & $-0.3961$ & $[-0.4265, -0.3633]$ \\
T minus C & Excess risk, delay 1 & $-0.0111$ & $[-0.0143, -0.0081]$ \\
T minus C & Excess risk, delay 2 & $-0.0335$ & $[-0.0385, -0.0287]$ \\
T minus C & Discrimination, delay 1 & $+0.0250$ & $[0.0178, 0.0329]$ \\
T minus C & Discrimination, delay 2 & $+0.0660$ & $[0.0558, 0.0770]$ \\

\bottomrule
\end{tabular*}\tabend
\tabletext{T, C and F denote Timestral, Chronos-2 and TimesFM-3 on 96 blocks. Risk uses expected single pinball over leads 1--2. The eight Holm-adjusted $p$ values round to 0.0016. Excess risk and discrimination are dependent.}

\lead{Signed perturbations.}\label{probeprotocol}
For 1,024 rows we preserve the first 16 and last 512 targets and both companions. The 496 intervening targets follow a standardized Gaussian seasonal process with lag eight, coefficient 0.6 and 512 burn-in steps, or its permutation. Recent targets and scored leads use $Y_t=aY_{t-8}+\beta X_{t-8}+\beta Z_{t-b}+\epsilon_t$ with $a=0$, $b=16$, loadings $\beta$ and error variance $1-2\beta^2$. Perturb the last eight $X$, preceding eight $Z$ and irrelevant last eight $Z$ by $\pm0.25$ times independent sign codes $c_1,c_2,c_3$. For median response $r_h=(m_h^+-m_h^-)/0.5$, loading $\sum_h r_h(c_{1h}+c_{2h})/(16\beta)$ has expectation one at the optimum.

\newpage
\subsection{Which part of the response moves?}\label{gates}

For Chronos-2 the response margin is 5\% of ideal loading. Both error margins use 10\% of comparator error within resamples. Early group responses guided selection of a layer-one shift. Against a matched random direction on 2,048-step shuffled histories, it lowers squared error by 0.109 [0.091, 0.127] and raises loading from 0.040 to 0.288 (third primary test).
At $\beta=\sqrt{0.34}$ the loading increase is 0.231 [0.202, 0.263]. At 2,048 steps with $\beta=0.40$ it is 0.282 [0.255, 0.309]. Correcting locally for inverse-transform curvature leaves an increase of 0.228 in the original comparison.

\lead{History and sign.}
On 2,048 histories cross the sign of the earlier $X$ relation with that of the final eight $X$ values. Project half the median difference between opposite queries on the original query. Seasonal minus shuffled changes are 0.096009 and $-0.089320$. The half difference of 0.092664 [0.088628, 0.096701] falls to 0.000149 $[-0.002182,0.002481]$ after disrupting alignment (24 Bonferroni comparisons). Means still reveal 66.36\% of signs. The half sum is just 0.003345 [0.002038, 0.004652]. Dependence on earlier $U$ excludes an additive $b(U,C_0)+g(C_0,c)$ at fixed background $C_0$ and varying query $c$ on this scale. Context-dependent gain or output nonlinearity could suffice.

The rotation test required both root mean squares to reach 0.010 on more than 75\% of histories. Only 56.1\% and 70.4\% qualified. The orientation rule produced no material excess-pinball benefit. Splitting examined histories gives no replication.

\lead{Timestral exchange.}
An irrelevant perturbation changed the contrast by more than 0.01. We use $\sum\tilde\mu_{ih}\tilde m_{ih}/\sum\tilde\mu_{ih}^2$ for conditional means and unperturbed medians centered within lead. The earlier 64 pairs gave $-0.115$ $[-0.168,-0.062]$ (98.33\%). On 768 new pairs we score pass one and intervene in both passes on 33 target positions at variate layers 3, 7, 11, 15, 19 and 23. Donors supply the sigmoid gate and the message (all attention probabilities and companion values). Keep the receiver's self value and add the output difference before projection.

For permuted (P) and seasonal (S) receivers the loadings in gate--message order PP, PS, SP, SS are $(0.1812,0.1053,0.0526,0.1044)$ and $(0.1653,0.0564,0.0748,0.0988)$. Code S as $+1$, P as $-1$. Twice the mean of the loadings weighted by each sign product gives the corresponding factorial effect. Even products agree on opposite vertices. Thus gate--message mismatch (matched minus mismatched 0.0651 [0.0596, 0.0710]) contributes zero to the natural difference. Receiver, gate, message and three-way terms give $-0.0120-0.0444-0.0273+0.0013=-0.0824$.

Materiality requires Holm rejection and 98.75\% limits beyond 0.04 in magnitude, about one third of the earlier contrast and one quarter of baseline 0.167. Equivalence needs 90\% limits inside $\pm0.04$. The gate limits $[-0.0513,-0.0380]$ and $[-0.0489,-0.0401]$ respectively establish neither. Message and receiver pass equivalence ($[-0.0347,-0.0199]$ and $[-0.0162,-0.0078]$). Matched noise fails equivalence (Section~\ref{response}). The secondary three-way 95\% interval is $[-0.0014,0.0040]$.

\newpage
\subsection{Restoring attention over time}\label{timingapp}
Here $A$ denotes the gap reduction $A_T$ of Section~\ref{timing}, with $\Delta$ meaning O minus L.
In each of the two studies of 256 pairs, a pair consists of two independent histories coupled across laws and lengths. For a given lead, the corresponding residue class modulo eight supplies the predictors of the future mean. We exchange the other seven chains between the two histories at the same time positions across all channels. We score each recipient before and after the exchange, then average the two recipients within pair. Moving the longer delay from 16 to 24 changes both lag and patch membership.

If the two views of a quantile are $m_e\pm d_e$, let $R_e$ average their losses and $\bar R_e$ score their midpoint. Convexity gives $J_e=R_e-\bar R_e\ge0$. With T denoting restored timing, the reduction decomposes as
\begin{equation}\label{timingdecomp}
 A=\Delta(\bar R_G-\bar R_{\mathrm T})+K,\qquad K=\Delta(J_G-J_{\mathrm T}).
\end{equation}
We test $K>A/4$ as a study-specific requirement that averaging the two views account for at least a quarter of the narrowing. We also evaluate $K^\star$ using the common oracle quantile as midpoint and each operation's own half-difference. We write $E_e=2\E d_e^2$.
\tablemark{timemargins}\tabstart
\begin{tabular*}{\linewidth}{@{\extracolsep{\fill}}lrrr r@{}}
\toprule
&\multicolumn{2}{c}{Delays 8, 16}&\multicolumn{2}{c}{Delays 8, 24}\\
Margin & Mean & Limits & Mean & Limits\\\midrule
$S_G^0(\mathrm L)$&8.041&[6.666,9.417]&5.407&[4.008,6.807]\\
$-S_G^0(\mathrm O)$&4.878&[3.504,6.252]&6.158&[4.503,7.814]\\
$A^0$&4.557&[3.651,5.463]&4.170&[3.288,5.051]\\
$S_G(\mathrm L)$&8.144&[6.987,9.301]&5.275&[4.120,6.431]\\
$-S_G(\mathrm O)$&5.209&[4.076,6.342]&5.685&[4.313,7.057]\\
$A-0.001364$&3.490&[2.747,4.232]&2.448&[1.737,3.160]\\
$K-A/4$&0.350&[0.044,0.655]&0.346&[0.062,0.629]\\
$K^\star$&1.578&[1.205,1.951]&1.362&[1.043,1.681]\\
$\Delta(E_G-E_{\mathrm T})$&17.229&[13.079,21.380]&14.781&[11.257,18.306]\\\bottomrule
\end{tabular*}\tabend
\tabletext{Values and limits are $1{,}000$ times each stated margin. Superscript 0 denotes original histories only. Each experiment has 256 independent pairs. The last row uses squared target units. All other rows use expected pinball. The 18 two-sided limits use a Bonferroni critical value of 3.020754 on 255 degrees of freedom times pair SD divided by 16.}

The G gaps are 0.013353 and 0.010960. The two $K$ estimates of 0.001563 and 0.001299 are 32.2\% and 34.1\% of the reductions. At 512 alone, $K-A/4$ is $-0.000079$ and $-0.000127$. At 2,048 it is 0.000779 and 0.000819. Matching the restored median RMS to G using opposite halves by law and length leaves $K$ at 0.001656 and 0.001192. Using the unmodified forecast as the reference, $\Delta(J_G-J_N)$ is $-0.003062$ and $-0.003441$. A reference-independent attribution would therefore be misleading.

The first experiment combined 67 retained and 189 new pairs after interruption, with six exact replay checks. The second used 256 separate pairs. Each pair counts once. The $K$ shares partition the narrowing differently from the task shares and cannot be added to them.

\newpage
\subsection{Separating changes in history and the future}\label{mem}
\lead{Weighting the observations that predict the future.}
Let $D$ collect the 24 displayed parents of the eight future means. Write $p$ for the future coefficient on the target eight steps earlier. In the 256-pair rescoring, the Gaussian weight mapping recurrent own lags $y$ toward L is $1.25^8\exp(-0.18\|y\|^2)$. The reported averages omit division by the mean weight 0.985. Effective size falls to 135.83. Pairing remains, though finite-sample weighted companion distributions can differ.

In standardized O the G saving at $p=0$ is 0.009377. At $p=0.6$ it is $-0.003358$ $[-0.005826,-0.000889]$ against positive L limits [0.000801, 0.007584]. The sign survives leave-one-out deletion. The interaction becomes $-0.008063$ $[-0.012016,-0.004110]$. At 2,048 steps G costs 0.003673 in standardized O and saves 0.006065 in L. Approximate limits cover eight comparisons on previously examined data.

For each displayed own lag integrate each Gaussian density against $(1-|x-y_i|/\delta)_+$ before dividing. Companion factors cancel. The product averages the continuous joint ratio over $|x_i-y_i|\le\delta$ with O density and rounding kernels. Expanding squares bounds the log-weight error by $0.18(2\delta\sum_i|y_i|+8\delta^2)$. This controls only the log weight. Summary data cannot verify the historical implementation.

\lead{Holding recent history fixed.}
For the comparison in Table~\ref{planning}, sample $D$, recent $C$ and older $U$ according to $f_{\rm L}(D) f_s(C\mid D) f_r(U\mid C)$ with older law $r$ and recent law $s$. Share $D$ across all four combinations and $C$ at fixed $s$. Future variance is 0.68. Some joins are atypical. The older law must condition on the entire displayed suffix. Reusing the recent law's latent suffix changes the kernel. No independent confirmation followed.

With normalization computed on the last 512 rows, the OO-minus-LO change is 0.001779. Using the LO or OO statistics for both histories gives 0.001691 and 0.001826. Under natural normalization, the risks of N, G and C3 fall by 0.017084, 0.019777 and 0.022667. We can cross the two original forecast vectors with the two realized G displacements and rescore without sorting the resulting hybrids. Replacing the baseline first contributes $-0.000197$ and then changing displacement adds $0.002891$. Reversing the order yields $-0.014063$ from displacement and $0.016756$ from baseline. These arithmetic combinations need not be attainable forecasts.

The simpler correction has center $x+b+c(m-x)$. For the more flexible one, it is $j+km+lx$, where $x$ is the last observation and $m$ the median. Fits pool 96 disjoint LL/OO calibration pairs with the same width multiplier within operation for both adjustments. With the flexible rule, amplification costs 0.002400 in LO and 0.003161 in OO against the equally adjusted original forecast. The OO-minus-LO change in saving reverses sign. Leaving out each calibration pair in turn gives a difference between $-0.000958$ and $-0.000613$. These are omission ranges, conditional on the evaluation draws. Thus the original positive change survives common normalization but can disappear after equal adjustment. It cannot be assigned uniquely to a change in G displacement.

\newpage
\section{Conditional information and regret}\label{conditional}\backguide
\label{bound}
The 24 displayed parents of the future mean are drawn under L. The recent 512 rows follow O conditional on these values. With $p=0.6$ and scaling from the last 512 rows, we redraw the first 1,024 rows independently given the older law and the last 1,024 rows. The chooser sees only this suffix. Conditioning matters \cite{strobl}. All native forecasts change. Among 2,048 conditional pairs per older law, the choice between G and N switches 465 times under L and 533 under O. For C3 against N the counts are 356 under L and 475 under O. The mean change in raw G saving (redraw minus original, weighting the laws equally) is $-0.000038$ (SE 0.000137). Separately, forcing opposite laws gives 1,445 G switches, including 1,122 with absolute savings of at least 0.001 on both sides. These comparisons are descriptive. We audited the conditional sampler, replayed six displayed arrays per root (24,576 in all) and rescored the saved forecasts without repeating neural inference.

\lead{Conditional sampling.}
In one residue chain let $Y_j=rY_{j-1}+0.4X_{j-1}+0.4Z_{j-2}+\epsilon_j$ with $r=0$ or 0.6 and suffix starting at 1. In continuous stationarity $Y_0\mid Y_1\sim N(rY_1,1)$. Given $Y_1-rY_0$, the pair $(X_0,Z_{-1})$ has both means equal to 0.4 times that innovation and covariance $I-0.16\mathbf1\mathbf1^\top$. For $Z_0$ the mean and variance are $0.4(Y_2-rY_1-0.4X_1)/0.84$ and $0.68/0.84$. We condition the older stationary law on the entire displayed suffix. Random rounding multiplies its Gaussian density by triangular kernels of radius $2^{-16}$. We propose latent suffixes from the product of those kernels and accept in proportion to the Gaussian density. The original extension draws 1,536 rows given the last 512. Conditioning also on the last 512 rows of this extension fixes the whole 1,024-row suffix. The remaining prefix then follows the law used for the redraw. The redraw samples a new latent suffix and backward path. This argument assumes independent streams, faithful numerical sampling and forecasts unaffected by batch neighbors.

\lead{A lower bound from disagreement.}
Let $D_b=\max(-b,\min(D_G,b))$ for $b=0.010$. Write $V_b$ for Equation~\eqref{regret} with $D_b$ in place of $D_G$. Let $F$ be the suffix and $Z$ the suffix and older law together. For independent copies $D_1,D_2$ of $D_b$ given $Z$, the antithetic correction \cite{giles}
\[
 K=\tfrac12\{(D_1)_++(D_2)_+-(D_1+D_2)_+\}
\]
equals half the smaller absolute gap on strict disagreement and zero otherwise. For $p(t)=\Pr(D_b>t\mid Z)$ and $q(t)=\Pr(D_b<-t\mid Z)$, set $a=\int p$, $d=\int q$ over $[0,b]$, $m=a+d$, $v=\min(a,d)$. Independence, $p+q\le1$ and concavity and homogeneity of $xy/(x+y)$ give
\[
 \E[K\mid Z]=\int pq\le\int\frac{pq}{p+q}\le\frac{ad}{a+d}=v-v^2/m
\]
with $0/0=0$. Let $M=\E|D_b|$. If $M=0$, both regret and correction vanish. Otherwise $\E m=M$, $\E v=V_b(Z)$ and Cauchy--Schwarz gives $\E(v^2/m)\ge V_b(Z)^2/M$. Since $V_b(Z)\le V_b(F)\le M/2$, monotonicity yields
\[
 \E K\le V_b(F)(1-V_b(F)/M)\le V_b(F)(1-V_b(F)/b).
\]
Fair signs of magnitude $b$ give $\E K=b/4$ under independent redraws. Forcing opposite signs gives $b/2$ with identical marginals, violating the bound.

\newpage
\pdfbookmark[2]{Sharpness and estimation}{sharpness}\phantomsection\lead{Sharpness and estimation.}\label{refinement}
For $M>0$, weighting by $|D_b|/M$ gives Bayes sign error $V_b(F)/M$ with zero mass on ties. Fixed magnitude $M$ and constant $\Pr(D_b>0\mid Z)=r\le1/2$ give $V_b(F)=Mr$ and $\E K=Mr(1-r)$, attaining the first bound. The cap is tight for $M=b$ or zero regret. Here $2\E K/M=2r(1-r)$ gives Cover and Hart's binary disagreement \cite{cover} without a nearest-neighbor limit. Schl\"uter et al.\ \cite{omission} relate accuracy loss on omitting features to a Gini difference. Our correction weights errors by their cost for a fixed choice set.

We use the cap. Four one-sided limits bound regret below at 512 (opposite laws) and 1,024 (twins), and above at 528 and 1,024 via feasible proxy decisions. We refine only the twin lower limit. Allocate 0.0125 per tail. With $\bar K\simeq0.00030822$, solve $4096\,\mathrm{kl}(\bar K/0.005\,\|\,\ell)=\log(80)$ on the lower branch (binary relative entropy). Using unrounded inputs gives $0.005\ell\simeq0.00025570$. Invert $v(1-v/0.010)$ on $[0,0.005]$ to get $0.00026260$ after rounding. Clipping cannot increase either sign moment, so the residual lower limit holds on the raw scale. Subtracting two such limits gives no guarantee for a raw gain. Coverage allows independent strata with different means but omits exploratory selection effects.

\lead{What the four moments measure.}
For a decision $s=+1$ (G) or $-1$ (N), the loss relative to perfect selection is $h(x,s)=(|x|-sx)/2$, with $x$ the clipped saving. At 512 the two opposite-law draws have the right mixture in expectation. Taking the better action on their average can only overstate the value of that visibility by Jensen's inequality. Subtracting this optimistic payoff from the average of their maxima gives the first lower statistic $K$. Its simpler lower bound needs no independent twins.

A proxy compares continuous Gaussian likelihoods of the preceding rows given the first 16 of the common 512, evaluated at the displays. It chooses G for a larger L likelihood or a tie. The 528-row statistic averages $h$ for that choice using 16 preceding rows. At 1,024, consider a rule that infers the older law and takes the sign on a prefix simulated under that law. When the proxy agrees with the assigned law, score each twin with the other's sign and average (fair randomization at zero). Otherwise charge the average absolute gap, covering any choice. These feasible rules bound ideal regret above in expectation.

\tabstart
\begin{tabular*}{\linewidth}{@{\extracolsep{\fill}}lrrr@{}}
\toprule
Visible rows and statistic & Mean & Lower & Upper\\\midrule
512,\enspace opposite laws & 595.17 & 523.00 & ---\\
528,\enspace short proxy & 3,418.59 & --- & 3,640.15\\
1,024,\enspace conditional twins & 308.22 & 255.70 & ---\\
1,024,\enspace simulated choice & 1,082.76 & --- & 1,232.06\\\bottomrule
\end{tabular*}\tabend
\captext{\textbf{Historical estimates.} Millionths of pinball loss, 4,096 roots. Limits before the conditional refinement, rounded outwards. For the upper limits divide the means by 0.010, invert on the upper branch and restore the scale.}

\lead{Scope of the evidence.}
The 1,445 forced switches use each history's own normalization and enter none of the four moments. This exploratory binary comparison leaves the ideal first step unresolved. Section~\ref{learned} compares fitted four-action rules on separate roots with a separate error budget. The reconstructed histories matched exactly. Only missing forecasts were recomputed, with one reassembled block matching its earlier digest. Each forecast counts once. The matched study uses another sample.
\newpage
\section{Weather observations and forecast adjustment}\label{weather}\backguide
\label{us}
NOAA USCRN Hourly02 \cite{noaa,diamond,bell} fields 35, 21 and 14 supply soil and surface temperature and solar radiation. Exclude target readings at or below $-99$, sentinel companions and nonzero companion flags. Require observed endpoints, at most 2\% missing per channel, gaps at most three hours interpolated internally with available endpoints, and all eight labels. Use 00, 08 and 16 UTC and a retrospective scale from the year ending 16 October 2026 at 00 UTC, also used in later fitting.

Of 114 stations, 90 met 80\% coverage and a 30-day maximum gap. Require shifted histories and at least 32 eligible origins per season starting December, March, June and September after excluding preliminary cases. Sample 12 without replacement in each of 332 strata from 65,753 cases at 83 stations (19 December 2025 at 08 to 15 October 2026 at 16 UTC). The paired three-SE margin $R_G-1.01R_N$ is 0.000084 $[-0.000134,0.000301]$. Post hoc G saving is $-0.00018417$ aligned and $-0.00088709$ shifted. The difference is 0.00070292 [0.000524, 0.000882] (SE 0.00005973 from joint covariance). Timely inputs reduce the cost. Restoring timing costs 5.777\% against N and also raises C3 risk from 0.010389 to 0.010755. Shifted C3 is unavailable.

For reference, the seasonal aligned risks for N, G, C3 and restored G were 0.01004942, 0.01023359, 0.01038923 and 0.01062998. Target-only risk was 0.01096597. The 28-day shift gave 0.01097278 for N and 0.01185987 for G. The post hoc difference uses coefficients $(1,-1,-1,1)$ on aligned N, G and shifted N, G. It cannot establish a gain from amplification on aligned inputs.

\lead{Later US fits.}\label{usadjust}
On 159 grid times starting 16 October 2026 a deterministic hash samples ten percent. Some past outcomes recur as inputs. Of 1,274 previously examined origins at 85 sites we fit on 647 through 10 November at 08 UTC, purge seven for labels to mature and weight the 620 origins from 11 November to 7 December equally. The original held-out study left all nine Holm tests unresolved. Its limits do not apply to these exploratory estimates.

In millionths of scaled twice pinball, issued N loss is 8171.2. G and C3 cost 635.4 and 777.0 more. With the mean, LS and smooth fits save 324.4 and 352.8 for G and 281.0 and 312.3 for C3 against equally adjusted N. Without it C3 costs 97.9 and 25.5. Keeping the original offsets and G center retains 295.3 and 326.8 of saving, the opposite only 19.2 and 18.5. An earlier affine imitation of G's median retains 3.5 and 11.5. These substitutions need not add.

In the same millionths, the weather design adds $(\mathrm{surface}_T-x)/s$ and $\mathrm{solar}_T/1000$ to $(1,u,v)$. Holding its widths fixed, we add $(\sum_{\ell=1}^8m_\ell-8m_h)/(7s)$ for each forecast at lead $h$. Against N with the same path feature, G saves 342.8 and 403.6 millionths, and C3 saves 283.9 and 321.8. Replacing the original path feature by $(m_G-m_N)/s$ saves 347.6 and 408.9 against that path control. The latter requires two calls. These contrasts compare complete fits. They do not measure the incremental gain from adding a path feature.

Before the path extension, adding weather terms reduces $H_G$ from 357.8 and 319.3 to 198.7 and 166.7 millionths. On a common shifted subset (635 fit and 591 evaluation origins), the fits on shifted inputs give positive $H_G$ of 230.6 and 214.8, yet G increases loss by 457.4 and 420.3. This experiment shifts these companions by 8,736 hours (364 days). The 28-day lag applies only to the seasonal panel.

\newpage

\subsection{German sampling and station sensitivity}\label{sampling}

DWD soil observations \cite{dwd1,dwd2} at 10 and 5 cm accompany six consecutive ten-minute solar energies ending on the hour. Multiply their sum in J/cm$^2$ by $10{,}000/3{,}600$ for W/m$^2$. Require valid values (exclude $-999$), soil quality 1 or 3, solar quality 3, measured soil endpoints, at most ten missing soil hours per series in gaps up to three, complete solar histories and all labels. No selected history needed interpolation. Recent files are provisional and device records cannot exclude every change.

We fixed the protocol for this retrospective study on 20 December 2026, before sampling, without public registration. We completed the original forecasts, adjustments and fits omitting individual months before extracting the evaluation labels for scoring.

Of 170 linked identifiers, 134 miss the monthly minimum of 24 eligible cases and 15 more fail device continuity. The issue grid was 00, 08 and 16 UTC. Of 15,372 grid times, 42 fail boundary checks, 1,728 lack complete solar history and six lack labels. Hash ranking approximates simple random sampling without replacement within phase, site and month. We fit on eight cases per stratum. The last possible fitting label is 30 June at 16 UTC and the earliest evaluation input is 10 July at 17 UTC. We include all eligible cases at sites with ranges below $1\,^\circ$C and up to 36 per stratum elsewhere. Monthly counts are 793, 851, 870 and 839. The last possible label is 30 November at 16 UTC.

\lead{Fitting.}\label{weights}
We minimize pinball loss over a nonnegative width multiplier by bisection on the loss subgradient. Smooth fitting uses a QR basis, LS start and BFGS. The shared rule adds $(b_0+b_2t_h)(\bar y-m)+(b_1+b_3t_h)(q-m)$ to each quantile for $t_h=(h-1)/31$, followed by sorting. The joint rule fits $m+s(b_0+b_1u+b_2v+b_3w_\tau)$ per lead. Both use smooth fitting and a $10^{-6}$ quadratic penalty toward zero or identity respectively.

\lead{Finite-panel inference.}
For $J$ equally weighted strata of $M_j$ eligible and $n_j$ sampled origins with within-stratum sample covariance $\widehat\Sigma_j$, the estimated covariance of the vector mean is
\begin{equation}\label{panelvar}
 J^{-2}\sum_{j=1}^J(1-n_j/M_j)\widehat\Sigma_j/n_j .
\end{equation}

Censuses contribute zero. This conditions on fits, scales and finite frame without assuming independent station weather. For ratios $X/Y$ with positive denominator separated from zero, invert $(X-rY)^2\le z^2(\widehat V_{XX}-2r\widehat V_{XY}+r^2\widehat V_{YY})$. Use $z=3$ for four primary contrasts and 4 for 111 others (approximate Gaussian union bound 0.03566 including absolute and relative limits). The 2\% references are issued N for $H_e$ and issued harm, no-mean intervention for $B_e$, equally adjusted N for final saving and matched C3 for direct advantage.

The retrospective five-SE design allows 80,000 two-sided intervals (Gaussian bound below 0.046), initially 30,030 and fewer than 30 further post hoc comparisons. Withhold direction for zero noncensus variance or a stratum exceeding half the variance (primary maximum 16.45\%). For fixed linear means, $19R_{-i,-j}=20R_{-i}+20R_{-j}-21R$ by cancellation. The eight deleted strata are censuses, so $V_{19}=(21/19)^2V_{21}$ for unchanged fits and scores. Other weights, scores and refits require new paired covariance.

\lead{Concentration.}
The two stations supply $b_X=X_{21}-(19/21)X_{19}$ of each fixed linear contrast. Their shares are 104.1\% [70.0, 203.0] of issued cost (other sites offset harm), 20.65\% of LS $H_G$ and 46.45\% [42.2, 51.6] of smooth $H_G$. Reweighting the remainder decreases smooth $H_G$ by 40.81\%. \newpage
\subsection{Alternative scales and benchmarks}\label{baselines}
Only scoring changes below. The floor replaces $s_i$ by $\max(s_i,1\,^\circ{\rm C})$. Equal weights on selected cases overrepresent census sites. For equal weight on eligible cases weight each station-month by population size.

\tablemark{weightrows}\tabstart
\begin{tabular*}{.99\linewidth}{@{\extracolsep{\fill}}llrrrr@{}}
\toprule
Sites & Evaluation & Issued G & LS with mean & Smooth with mean & Smooth C3\\\midrule
21 & Winter scale & $-0.005790$ & $+0.013147$ & $+0.008754$ & $+0.007015$\\
21 & Unscaled & $-0.003293$ & $+0.032720$ & $+0.021247$ & $+0.016495$\\
21 & One-degree floor & $-0.001869$ & $+0.008659$ & $+0.005838$ & $+0.004508$\\
21 & Selected origins & $-0.009596$ & $+0.021241$ & $+0.014811$ & $+0.011892$\\
21 & Eligible origins & $-0.004224$ & $+0.014911$ & $+0.010560$ & $+0.008296$\\
19 & Winter scale & $+0.000262$ & $+0.008115$ & $+0.005705$ & $+0.004298$\\
19 & Unscaled & $-0.001311$ & $+0.034710$ & $+0.022737$ & $+0.017547$\\
19 & Selected origins & $+0.000360$ & $+0.008184$ & $+0.005798$ & $+0.004364$\\
19 & Eligible origins & $+0.000755$ & $+0.008458$ & $+0.006120$ & $+0.004582$\\
\bottomrule
\end{tabular*}\tabend
\tabletext{Savings over the original model under each matching rule, keeping all fits fixed. Positive values favor the intervention. The last column also uses the mean. Degrees apply only to the unscaled rows. The floor is inactive on the retained panel.}

Neither smooth adjusted gain relies on a small winter range. Unscaled losses in degrees are quantile scores. On both panels the five-SE intervals for unscaled issued savings of G and C3 include zero.

For smooth losses $N,G$ with mean, excluding the two low-range sites raises the percentage advantage by 1.57 points (paired delta limits 0.22--2.91), with sign given by the contrast $b_G N_{19}-b_N G_{19}$ [0.000031, 0.000633]. Absolute saving changes by $-0.003049$ $[-0.003296,-0.002802]$. These comparisons are post hoc.

\lead{What simple rules already achieve.}
Persistence repeats the last temperature, making the score absolute error since the deciles average 0.5. Climatology takes empirical quantiles of 32 fitting labels by station and lead. Calibrated persistence adds quantiles of their changes from the last reading. Both interpolate at zero-based index $31\tau$. On 21 sites these rules lose 0.951154, 2.528848 and 0.817686 against 0.211547 for issued N and 0.202982 for smooth G with mean. On 19 the corresponding risks are 0.421133, 1.097218, 0.365932, 0.098990 and 0.094368.

N saves 77.76\%, 91.63\% and 74.13\% [73.34, 74.91] against those references (76.49\%, 90.98\% and 72.95\% retained). Smooth G with mean saves 75.18\% [74.50, 75.85] against calibrated persistence and 74.21\% [72.50, 75.86] retained. All 135 paired lower limits are positive across three references, five rules, three operations and three evaluations (21, fixed and refitted 19). The smallest is 60.72\% for LS C3 without mean against calibrated persistence on fixed 19. These tests share predictions. Empirical rules use one fitting season, omit companions and ignore hour-specific effects.

\lead{A switch changes two things.}
With superscripts 0 for issued and 1 for smooth with mean, the 4.05\% switch saving and 4.13\% matched saving differ by construction,

\begin{equation}\label{switchratio}
 1-\frac{R_G^1}{R_N^0}
 =\left(1-\frac{R_N^1}{R_N^0}\right)
 +\frac{R_N^1}{R_N^0}\left(1-\frac{R_G^1}{R_N^1}\right).
\end{equation}

\newpage
\subsection{How small can the advantage become?}\label{hindsight}
We permit each forecast the same nine choices after observing outcomes. They include issuance, LS and smooth fits with no extra predictor, mean or 24-hour lag, the shared rule and the joint fit. Transfers, refits and weighting changes are excluded. For N, G and C3 in order, joint risks are 0.211860, 0.202199 and 0.204104 on 21 stations. The shared rule uniquely minimizes each operation's observed risk on both panels.

\tablemark{minima}\tabstart
\begin{tabular*}{.99\linewidth}{@{\extracolsep{\fill}}lrrrrrrr@{}}
\toprule
&\multicolumn{3}{c}{Minimum risk}&\multicolumn{2}{c}{Smooth G + mean}&\multicolumn{2}{c}{Minimum G}\\
\cmidrule(lr){2-4}\cmidrule(lr){5-6}\cmidrule(lr){7-8}
Sites & N & C3 & G & vs N & vs C3 & vs N & vs C3\\\midrule
21 & 0.210463 & 0.203517 & 0.201936 & 3.554\% & 0.263\% & 4.051\% & 0.777\%\\
19 & 0.098804 & 0.094426 & 0.093190 & 4.489\% & 0.061\% & 5.682\% & 1.309\%\\
\bottomrule
\end{tabular*}\tabend
\tabletext{Scaled twice pinball. Each percentage is $100(1-R_G/R_{\rm ref})$ using the indicated G procedure and the observed minimum for its comparator. The advantage over the best scaling rule is small. Choosing after evaluation gives no prospective policy or interval for a selected winner.}

On 19 stations the smooth G percentage against the best C3 fit is just 0.061\%. This comparison allows C3 to choose after evaluation while holding G fixed. Letting both choose increases the point advantage. Neither comparison estimates the risk of a rule that must choose before seeing future outcomes.

\lead{How to interpret these comparisons.}
Figure~\ref{german} keeps the original fits in both panels. Section~\ref{adjusted} also reports refitted estimates. The contrasts condition on the sampled frame and fitted maps. The 19-station population removes two influential stations. Holding a map fixed isolates changes in the evaluation population. Refitting also changes the map. The minimum in Table~\ref{minima} uses observed evaluation losses. A forecaster would have to select a rule before those outcomes arrived. Both countries score the first eight leads. The stations, eligibility rules, fitting samples and scales differ. \par\lead{Notation for the weather comparisons.} In Equation~\eqref{switchratio} the first term measures the effect of adjusting N. The second weights the matched intervention gain by the adjusted-to-issued risk ratio for N. For the fits, $x$ is the last reading, $m$ the median forecast and $s$ the station scale. Thus $u=(m-x)/s$, $v=(\bar y-m)/s$ and $w_\tau=(q_\tau-m)/s$. For a given fit, $H_e$ is the change in saving over N when the target history mean is added.
\newpage

\section{Decision rules and oracle bounds}\label{decisionproof}\backguide
\subsection{Which observations can guide the action?}
Each independent root contains three histories. All end in the same 512 displayed rows $R$. The eight target and sixteen companion values used in the future mean come from L. The rest of $R$ follows O conditional on those values. Thus this experiment differs from the matched comparison even when an older segment comes from O. We use $p=0.6$, conditional variance $0.68$, eight leads and nine deciles throughout. Each score is the average expected single pinball loss under that future distribution. We sort the deciles within lead after inverse transformation. One choice covers all 72 terms.

Assign a hidden older law $s$ with equal counts. Extend $R$ under $s$ by 512 earlier rows to make $F$. Extend $F$ twice independently under $s$ by another 1,024 to form $H_1,H_2$. For $H_3$ repeat both extensions independently under the other law starting from $R$. Every extension uses the entire displayed conditioning block (Appendix~\ref{bound}). Only the first two are conditional twins. Given $R$ and either assignment, the weights $(1/4,1/4,1/2)$ recover the equal mixture. A statistic using just the twins recovers this population on averaging the two assignments. The folds have equal counts of each law. Each fold contains 9,216 roots, independent conditional on allocation. Each forecast must be a deterministic function of its history alone. Batch checks on artificial cases cannot prove isolation on every possible history.

\lead{Predicting the return from an edit.}
For each member write $z$ for native-relative savings clipped separately at $\pm b$, $b=0.010$, with $z_N=0$. The 66 predictors from $R$ are the last 16 rows of all three series and their means and population standard deviations over the last 32, 128 and 512 rows. In the older half of $F$, choose $q\in\{0,1\}$ by the smaller sum of squared residuals
\begin{equation}\label{classes}
 \sum_{j=16}^{511}(Y_j-rY_{j-8}-0.4X_{j-8}-0.4Z_{j-16})^2,
 \quad r\in\{0,0.6\},
\end{equation}
using class 0 at equality (Equation~\eqref{law}). This diagnostic uses knowledge of the simulation. Class 0 selects $r=0$, class 1 selects $0.6$. The rule sees no labels. For each class fit slopes on recent predictors standardized over training roots, with intercept, to $(z_1+z_2)/2$ and $z_3$ as two examples per training root, grouped by their inferred classes. Here subscripts denote members. An empty class uses the pooled mean. Ridge minimizes mean squared error plus $0.01$ times squared slope norm.

\lead{Learning what the prefix changes.}
Within each class standardize 72 features of the first 1,024 rows using both training twins. In eight successive blocks of 128 per series use the mean, standard deviation and mean product of centered values eight steps apart. Regress $z_1-z_2$ on the difference of these features by the same ridge criterion without intercept. Add the fitted slopes applied to the individual standardized prefix to the relevant class prediction. The third history contributes to the baseline fit only. An empty class adds zero. Use only opposite-fold transforms with scales floored at $10^{-8}$. Select the largest predicted saving, breaking ties in order N, G, C3, W. Average classes at 512 rows and use the inferred class at 1,024.

\newpage
\subsection{Identification and simultaneous inference}\label{witness}
For a menu of $m$ actions let $J_m(I)=\E\max_a\E[z_a\mid I]$. At full visibility $H$, forecast risk is a function of $H$, hence $J_m(H)=\E\max_a z_a$. Define $V_m(I)=J_m(H)-J_m(I)$. Giving the chooser more observations can only reduce $V_m$ by conditional Jensen. The model still receives the same input. Let $g=\sum_i w_i z_i$, $O=\sum_i w_i\max_a z_{ia}$ and $Q,P,D$ be the weighted payoffs from the fitted short, middle and full rules within one root. Write
\[
 K_m=\tfrac12(\max_a z_{1a}+\max_a z_{2a})-\max_a (z_{1a}+z_{2a})/2 .
\]
Conditional on $F,s$, Jensen bounds the expected last maximum below by $\max_a\E[z_a\mid F,s]$. Hiding $s$ can only raise regret. Thus $\E K_m\le V_m(F)\le \E(O-P)$. For two actions apply the sharper inversion in Appendix~\ref{bound}. Directly, $\E(O-\max_a g_a)\le V_4(R)\le\E(O-Q)$.

For any menu the maximum of a payoff vector or a weighted average lies in $[0,b]$ because N is available. Thus $0\le K_m\le b$ by convexity. Similarly the direct gap $O-\max_a g_a$ lies in $[0,b]$. A fitted rule can earn $-b$, so its shortfall can reach $2b$. In the binary menu any two choices differ by at most $b$ and $K_2\le b/2$.

\lead{The first step.}
Write $\Gamma_m=J_m(F)-J_m(R)$. A gate $w(R)$ is one when the two class predictions choose different actions and zero otherwise. Given training and $R$, the fitted middle payoff is no higher in expectation than the middle optimum and $\max_a g_a$ is optimistic for the short optimum. Their ideal difference is nonnegative conditional on $R$, so $\E[w(P-\max_a g_a)]$ bounds $J_m(F)-J_m(R)$ below. Since $Q$ is feasible at $R$, $\Gamma_m\le\E(O-Q-K_m)$ for $m=3,4$. For $m=2$ subtract the refined residual lower limit from the upper limit on $\E(O-Q)$ capped at $b/2$. Intersect with the logical range. Fitted changes use paired scores $P-Q,D-P,D-Q$. Exchanging the full choices on the twins measures their mean advantage over the swapped choices, with no third member.

\lead{How to read a bound.}
For a variable in $[0,1]$ use binary relative entropy as in Appendix~\ref{bound}. Convexity bounds the exponential moment by the Bernoulli chord. Independence and the arithmetic--geometric mean inequality bound the product by that for a common average mean. Optimizing the exponent gives the stated tail even under fixed balance. For signed scores scaled to $|X|\le1$, test mean at most $u$ using the equally weighted average over $\lambda=0.025,0.05,0.1,0.2,0.4,0.6,0.8$ of
\[
 \exp\{\lambda\textstyle\sum_i X_i+[\log(1-\lambda)+\lambda]\sum_i X_i^2
             -n\log(1+\lambda u)\}.
\]
Each term is bounded by $\prod_i[(1+\lambda X_i)/(1+\lambda u)]$ since the quadratic remainder in $\log(1+\lambda x)$ divided by $x^2$ is smallest at $-1$ (integrate the second derivative). The product has expectation at most one under the null by the same mean inequality. Invert Markov's inequality at the allocated threshold. Condition on training separately in each direction and average the restored limits. A union bound covers both folds despite their dependence. For the upper limits negate the score before inversion and reverse the sign after restoring its scale.

\newpage
\subsection{Oracle capture and the best fixed action}\label{oracleproof}
\lead{The strongest fixed action.}
Let $P_t$ be the root payoff of paired ridge with $t$ visible rows. Its gain is $\theta_t=\E P_t-\max_a\E g_a$, averaging the two rules' means on new roots, each conditional on its own training fold. We do not refit on all roots. Compare $P_t$ with each fixed payoff $g_a$ on the same roots, scaling by $b$ for N and $2b$ otherwise. Average the two lower limits in loss units for each action, then take their minimum $L_t$. Fix any population maximizer before training. The minimum cannot exceed its limit, so this intersection--union argument needs coverage only for that action ($0.00125/2$ per fold). It gives no simultaneous guarantee for individual actions. The observed leader is descriptive.

\lead{Full-history opportunity.}
Set $\Omega=\min_a\E(O-g_a)$ and $r_t=\E(O-P_t)$. Then $\theta_t=\Omega-r_t$. Bound each constant regret on all roots at the scales above and minimize the endpoints separately to get $[\ell,h]$ for $\Omega$. For $r_t\in[d_t,e_t]$ average the restored fold endpoints using scale $2b$. Capture is undefined at $\Omega=0$. We report a ratio interval only if $\ell>0$. The prespecified interval for $C_t=\theta_t/\Omega$ is $[1-e_t/\ell,1-d_t/h]$.

\lead{A post hoc implication.}
Subtracting separate bounds allows an unfavorable combination of extremes that paired differences can exclude. On the same joint event,
\[
 C_t\ge L_t/\Omega\ge q_t=
 \begin{cases} L_t/h & L_t\ge 0,\\ L_t/\ell & L_t<0.\end{cases}
\]
The worst denominator switches with the sign. Raise the lower endpoint to $\max\{1-e_t/\ell,q_t\}$ and keep the upper endpoint. This ratio of population means can be negative.
\tabstart\setlength{\tabcolsep}{4pt}\begin{tabular*}{\linewidth}{@{\extracolsep{\fill}}lrrrr@{}}
\toprule Rows & Share & Prespecified & $q_t$ & Post hoc intersection\\\midrule
$512$ & $-0.11$ & $[-18.00, 15.42]$ & $-0.85$ & $[-0.85, 15.42]$\\
$1,024$ & $5.16$ & $[-12.18, 20.17]$ & $1.95$ & $[1.95, 20.17]$\\
$2,048$ & $4.89$ & $[-12.48, 19.93]$ & $1.74$ & $[1.74, 19.93]$\\
\bottomrule\end{tabular*}\tabend
\captext{Percentage of full-history opportunity captured by paired ridge. Estimates round to nearest and bounds outward, using unrounded inputs. The wide upper limits leave the magnitude uncertain.}
\lead{Same visibility.}
The restricted ideal has opportunity $\Omega-V_4(I_t)$ and the rule's shortfall is $r_t-V_4(I_t)$. Subtract endpoints in opposite order and impose nonnegativity. For a positive denominator interval take the four corner ratios with the original $\Omega-r_t$ interval and cap the upper limit at one. Use the original band at full visibility. Clipping can change the best constant and create ties. Raw comparisons minimize unmodified risk.

\lead{One error budget.}
The 23 directional statements in Appendix~\ref{tails} use $0.04775$, the four constant and six fitted regret intervals $20/16000$, and the five alternatives $120/120000$ (60 signed comparisons, 30 fixed-action limits and 30 visibility changes). The 18 history cells share roots and reuse the three paired-ridge tests. The union bound gives at least 95\% joint coverage for this checkpoint and law. The post hoc implication uses no further error allowance. Both independent calculations use the same experiment.

\newpage
\subsection{Which effects are supported?}\label{tails}
Positive fitted differences favor the longer history or larger menu. The first step adds 512 rows, the second adds 1,024. The direct gain compares the endpoints on those same roots. Entries are millionths of expected pinball loss. Raw changes use the same decisions and have no simultaneous limits. The last column gives the reciprocal tail probability per inversion. Limits are rounded outwards.

\tabstart\setlength{\tabcolsep}{3pt}\begin{tabular*}{\linewidth}{@{\extracolsep{\fill}}rlrrlrr@{}}
\toprule No. & Quantity & Mean & Limit & Side & Raw & $1/\alpha$\\\midrule
$1$ & Twin gap, binary residual & $328.0$ & $311.3$ & lower & --- & $\mathstrut 80$\\
$2$ & Fitted first step, N and G & $3.4$ & $-17.5$ & lower & $2.4$ & $800$\\
$3$ & Fitted first step, add C3 & $1.3$ & $-30.2$ & lower & $0.8$ & $800$\\
$4$ & Fitted first step, all four & $146.1$ & $57.3$ & lower & $117.4$ & $800$\\
$5$ & Gated first step, N and G & $-16.5$ & $-36.6$ & lower & --- & $800$\\
$6$ & Gated first step, add C3 & $-33.8$ & $-66.4$ & lower & --- & $800$\\
$7$ & Gated first step, all four & $-839.6$ & $-952.3$ & lower & --- & $\mathstrut 800$\\
$8$ & Add C3 at 1,024 & $-2.1$ & $-33.5$ & lower & $-1.6$ & $4000$\\
$9$ & Add W at 1,024 & $144.8$ & $47.8$ & lower & $116.7$ & $4000$\\
$10$ & Change in first step with W & $144.8$ & $45.1$ & lower & $116.7$ & $\mathstrut 800$\\
$11$ & $O-Q$, N and G & $1533.3$ & $1639.9$ & upper & --- & $4000$\\
$12$ & $O-Q-K_3$, add C3 & $1417.3$ & $1549.2$ & upper & --- & $4000$\\
$13$ & $O-Q-K_4$, all four & $2296.0$ & $2436.9$ & upper & --- & $\mathstrut 4000$\\
$14$ & Twin gap $K_4$ & $482.2$ & $429.5$ & lower & --- & $400$\\
$15$ & Fitted second step & $-7.5$ & $-62.0$ & lower & $-10.0$ & $800$\\
$16$ & $O-P$, all four & $2632.1$ & $2778.0$ & upper & --- & $4000$\\
$17$ & Exchange of twin choices & $20.9$ & $-37.0$ & lower & $25.6$ & $\mathstrut 4000$\\
$18$ & Direct gap $O-\max_a g_a$ & $1212.2$ & $1130.6$ & lower & --- & $400$\\
$19$ & Fitted direct gain & $138.6$ & $51.3$ & lower & $107.5$ & $800$\\
$20$ & $O-Q$, all four & $2778.2$ & $2917.5$ & upper & --- & $\mathstrut 4000$\\
$21$ & Against best fixed at 512 & $-3.0$ & $-22.2$ & lower & $-2.4$ & $1600$\\
$22$ & Against best fixed at 1,024 & $143.2$ & $57.2$ & lower & $115.0$ & $1600$\\
$23$ & Against best fixed at 2,048 & $135.7$ & $51.0$ & lower & $105.1$ & $1600$\\
\bottomrule\end{tabular*}\tabend

\lead{Reading the statistics.}
Row 1 reports the mean twin gap and the lower limit for the residual after inversion. Together with rows 14 and 18 it uses all 18,432 roots and relative entropy. The other rows use two test folds of 9,216. Their signed scales are $b$ for binary scores, $4b$ for row 10 and $2b$ otherwise, except for comparisons with constants (Appendix~\ref{oracleproof}). Row 10 subtracts the first step without W from that with W. Rows 5--7, 11--14, 16, 18 and 20 bound ideal quantities indirectly. Row 17 compares the assigned prefixes only. Rows 21--23 estimate a minimum over actions. Their test compares each rule with a fixed action chosen for the population.

The ideal first-step intervals for N and G, then adding C3 and then W, are $[0.0, 1328.5]$, $[0.0, 1549.2]$, $[0.0, 2436.9]$. The binary residual alone gives $[0.0, 4688.7]$ for the first step. Only a strictly positive unrounded lower limit supports an improvement. Offering W changes saving at 512 by $-0.071$ clipped and $-0.013$ raw. Subtract these changes from the effects at 1,024 to obtain row 10.
\newpage
\subsection{Action frequencies and expected losses}\label{usage}
The three menus use the same predicted scores. Adding an action changes the choice only when the new action wins. In particular any change after adding W must enter W. The chooser takes the maximum of predicted savings, with a known zero for N.

\tablemark{menus}\tabstart\setlength{\tabcolsep}{3pt}\begin{tabular*}{\linewidth}{@{\extracolsep{\fill}}lrrrrrrr@{}}
\toprule Menu, rows & Risk & Clipped & Raw & N & G & C3 & W\\\midrule
N & $0.286994$ & $0.0$ & $0.0$ & $100$ & $0$ & $0$ & $0$\\
G & $0.292136$ & $-3308.7$ & $-5142.4$ & $0$ & $100$ & $0$ & $0$\\
C3 & $0.295103$ & $-4633.5$ & $-8109.7$ & $0$ & $0$ & $100$ & $0$\\
W & $0.288520$ & $-1300.8$ & $-1526.5$ & $0$ & $0$ & $0$ & $100$\\
N, G, 512 & $0.286996$ & $-2.9$ & $-2.4$ & $99.7$ & $0.3$ & $0.0$ & $0.0$\\
N, G, 1,024 & $0.286994$ & $0.5$ & $0.0$ & $99.4$ & $0.6$ & $0.0$ & $0.0$\\
N, G, 2,048 & $0.287001$ & $-5.1$ & $-7.6$ & $98.9$ & $1.1$ & $0.0$ & $0.0$\\
Add C3, 512 & $0.286996$ & $-2.9$ & $-2.4$ & $99.7$ & $0.3$ & $0.0$ & $0.0$\\
Add C3, 1,024 & $0.286995$ & $-1.6$ & $-1.6$ & $99.2$ & $0.3$ & $0.5$ & $0.0$\\
Add C3, 2,048 & $0.286997$ & $-2.7$ & $-3.1$ & $98.6$ & $0.8$ & $0.6$ & $0.0$\\
All four, 512 & $0.286996$ & $-3.0$ & $-2.4$ & $99.6$ & $0.3$ & $0.0$ & $0.1$\\
All four, 1,024 & $0.286879$ & $143.2$ & $115.0$ & $70.8$ & $0.1$ & $0.5$ & $28.6$\\
All four, 2,048 & $0.286889$ & $135.7$ & $105.1$ & $71.1$ & $0.4$ & $0.6$ & $27.9$\\
\bottomrule\end{tabular*}\tabend
\tabletext{Risk in original units. Savings over N in millionths. The last four columns give weighted percentages of decisions. Rows N through W are constants. The average raw risk is taken before differencing.}
\lead{Conditional twins.} The two assigned histories have identical final 1,024 rows. The third history contributes to the mixture but never to the switch rate. Descriptive standard errors use the two fixed strata.
\tablemark{twins}\tabstart\setlength{\tabcolsep}{3pt}\begin{tabular*}{\linewidth}{@{\extracolsep{\fill}}lrrrrrrr@{}}
\toprule Edit, law & Flips & \% & SE & $K$ & Change & Abs. & Near\\\midrule
G, L & $2139$ & $23.2$ & $0.4$ & $312.5$ & $74.8$ & $7115.8$ & $1273$\\
G, O & $2496$ & $27.1$ & $0.5$ & $343.5$ & $122.9$ & $6520.3$ & $1545$\\
G, Mix & $4635$ & $25.1$ & $0.3$ & $328.0$ & $98.8$ & $6818.1$ & $2818$\\
C3, L & $1530$ & $16.6$ & $0.4$ & $236.3$ & $25.7$ & $6732.8$ & $914$\\
C3, O & $2252$ & $24.4$ & $0.4$ & $322.5$ & $56.2$ & $6879.1$ & $1296$\\
C3, Mix & $3782$ & $20.5$ & $0.3$ & $279.4$ & $41.0$ & $6805.9$ & $2210$\\
W, L & $2851$ & $30.9$ & $0.5$ & $243.7$ & $61.2$ & $4166.4$ & $3315$\\
W, O & $2329$ & $25.3$ & $0.5$ & $155.9$ & $51.5$ & $3483.3$ & $3145$\\
W, Mix & $5180$ & $28.1$ & $0.3$ & $199.8$ & $56.3$ & $3824.9$ & $6460$\\
\bottomrule\end{tabular*}\tabend
\tabletext{Opposite strict signs against N out of 9,216 pairs per older law or 18,432 pooled. SE in percentage points. $K$ uses clipped gaps. Mean second-minus-first saving and mean absolute change use raw gaps, all in millionths. Near counts individual savings of magnitude below 1,000 millionths across both twins.}
Across the 55,296 members, 0 have ties for best raw action. Clipping creates 2,145 additional ties. The class predictions disagree on 174, 261 and 10,561 roots in increasing menu order. Clipping makes W a joint winner on 126 members where it lost on raw risk. Paired ridge chooses W on 0, 88 and 88 of those members as visibility increases. All roots remain in the analysis.

\newpage
\subsection{Which older law do the twins share?}
The older law in this comparison identifies the two twins at each root. The third history always has the opposite older law. This grouping describes the assignment of histories to a root. It does not condition all three histories on the same older law.
\tablemark{lawcounts}\tabstart\begin{tabular*}{.94\linewidth}{@{\extracolsep{\fill}}llrrrrr@{}}
\toprule Twins & Menu & Rows & N & G & C3 & W\\\midrule
L & NG & 512 & 36,760 & 104 & -- & --\\
L & NG & 1,024 & 36,666 & 198 & -- & --\\
L & NG & 2,048 & 36,473 & 391 & -- & --\\
\addlinespace
L & NGC3 & 512 & 36,760 & 104 & 0 & --\\
L & NGC3 & 1,024 & 36,582 & 114 & 168 & --\\
L & NGC3 & 2,048 & 36,345 & 283 & 236 & --\\
\addlinespace
L & NGC3W & 512 & 36,720 & 104 & 0 & 40\\
L & NGC3W & 1,024 & 26,250 & 32 & 168 & 10,414\\
L & NGC3W & 2,048 & 26,277 & 150 & 236 & 10,201\\
\midrule
O & NG & 512 & 36,756 & 108 & -- & --\\
O & NG & 1,024 & 36,642 & 222 & -- & --\\
O & NG & 2,048 & 36,464 & 400 & -- & --\\
\addlinespace
O & NGC3 & 512 & 36,756 & 108 & 0 & --\\
O & NGC3 & 1,024 & 36,540 & 134 & 190 & --\\
O & NGC3 & 2,048 & 36,367 & 270 & 227 & --\\
\addlinespace
O & NGC3W & 512 & 36,732 & 108 & 0 & 24\\
O & NGC3W & 1,024 & 25,984 & 50 & 190 & 10,640\\
O & NGC3W & 2,048 & 26,150 & 152 & 227 & 10,335\\
\bottomrule\end{tabular*}\tabend
\tabletext{Action frequencies in quarter units. Each of 9,216 roots per stratum contributes one unit per twin and two for the third history, for 36,864 units per row. Dashes indicate unavailable actions. Divide each entry by the row total for a proportion. Rows within a stratum reuse the same roots.}

\lead{Ties and the choice of W.}
Among all 2,145 histories newly tied for first after clipping, paired ridge chooses W on 0, 601 and 597 in order of increasing visibility. W need not be among the tied winners for the fitted rule to select it. Among the 126 histories on which W newly joins the winners, the corresponding counts are 0, 88 and 88. These are counts of individual histories, without mixture weights. Neither comparison estimates the effect of offering W to the rule.
\newpage
\subsection{What can be recovered with the same observations?}\label{visibility}
The ideal rule sees the same rows as the fitted selector. It can use the true conditional distribution of the unobserved prefix. Its shortfall relative to full visibility measures the cost of missing information. The remaining distance from the fitted rule to this ideal measures selector error.
\tablemark{same}\tabstart\setlength{\tabcolsep}{2pt}\begin{tabular*}{\linewidth}{@{\extracolsep{\fill}}lrrrrr@{}}
\toprule Rows & $r_t$ & Interval & Opportunity & Error & Share (\%)\\\midrule
$512$ & $2778.2$ & $[2471.3, 3105.3]$ & $[0.0, 1791.3]$ & $[0.0, 1974.7]$ & ---\\
$1,024$ & $2632.1$ & $[2332.5, 2952.2]$ & $[0.0, 2492.4]$ & $[0.0, 2522.7]$ & ---\\
$2,048$ & $2639.6$ & $[2339.6, 2960.1]$ & $[2631.7, 2922.0]$ & $[2339.6, 2960.1]$ & $[-12.5, 20.0]$\\
\bottomrule\end{tabular*}\tabend
\tabletext{Prespecified simultaneous bounds in millionths. The first two numeric columns concern the full oracle. The last three restrict the oracle to the visible window. A dash withholds a percentage when the denominator may vanish.}
\lead{Fixed comparisons.} Use the component limits only through their minimum. Each action has its own normalization and the fitted rule stays fixed when changing the comparator.
\tablemark{limits}\tabstart\setlength{\tabcolsep}{3pt}\begin{tabular*}{\linewidth}{@{\extracolsep{\fill}}llrrrrr@{}}
\toprule Rows & Action & Mean & Fold 1 & Fold 2 & Combined & Raw\\\midrule
$512$ & N & $-3.0$ & $-26.2$ & $-18.2$ & $-22.2$ & $-2.4$\\
 & G & $3305.7$ & $3087.8$ & $3023.2$ & $3055.5$ & $5140.0$\\
 & C3 & $4630.5$ & $4400.4$ & $4337.7$ & $4369.1$ & $8107.2$\\
 & W & $1297.8$ & $1121.4$ & $1149.2$ & $1135.3$ & $1524.1$\\
$1,024$ & N & $143.2$ & $46.7$ & $67.6$ & $57.2$ & $115.0$\\
 & G & $3451.9$ & $3213.1$ & $3161.3$ & $3187.2$ & $5257.5$\\
 & C3 & $4776.7$ & $4515.4$ & $4466.6$ & $4491.0$ & $8224.7$\\
 & W & $1443.9$ & $1281.7$ & $1320.6$ & $1301.1$ & $1641.6$\\
$2,048$ & N & $135.7$ & $34.4$ & $67.5$ & $51.0$ & $105.1$\\
 & G & $3444.4$ & $3200.4$ & $3162.2$ & $3181.3$ & $5247.5$\\
 & C3 & $4769.2$ & $4503.1$ & $4467.4$ & $4485.3$ & $8214.7$\\
 & W & $1436.4$ & $1267.3$ & $1318.5$ & $1292.9$ & $1631.6$\\
\bottomrule\end{tabular*}\tabend
\tabletext{Paired advantages over each constant in millionths. Fold columns are lower limits in loss units scaled for display. Only the smallest combined limit at each window is used for inference against the best fixed choice.}
\lead{Full-history opportunity.} The simultaneous regret intervals for always choosing N, G, C3 and W respectively are $[2631.7, 2922.0]$, $[5788.5, 6384.9]$, $[7097.5, 7723.5]$, $[3819.1, 4341.3]$. Raw opportunity is $3243.9$ millionths. For the three windows the raw regrets are $3246.3, 3128.9, 3138.9$ millionths and the descriptive shares recovered are $-0.1, 3.5, 3.2$\% in order. Raw and bounded calculations each use their own benchmark. 
\lead{Why no share at 1,024 rows?}
A positive paired gain implies some opportunity even for the ideal chooser limited to 1,024 rows. The prespecified calculation for that chooser uses separate bounds whose denominator interval still includes zero. The denominator in Appendix~\ref{oracleproof} is positive throughout.
\newpage
\section{Alternative selectors and changes of action}\label{selectors}\backguide
\label{challengers}
Direct ridge and histogram boosting see the same predictors as paired ridge at each window (66, 67, 139). Boosting+, extremely randomized trees and a policy tree also receive summaries of each visible 512-row block, giving 86, 107 and 219 predictors. The extra summaries include means, dispersions, serial products at lags 1, 8 and 16 and contemporaneous and lagged cross-products. The policy tree optimizes the payoff of a single action in each leaf. The other four methods predict action values relative to N.

\refstepcounter{figure}\label{methods}\ifdefined\pdfliteral\pdfliteral direct {/Figure << /Alt (Paired ridge minus each of five alternative rules, at three windows. Rows give estimates, simultaneous intervals and raw differences in millionths. Positive favors paired ridge. Numerical entries accompany the marks.) >> BDC}\fi%
\par\medskip\noindent\begingroup\small\setlength{\unitlength}{1pt}\begin{picture}(455,316)
\put(0,303){\makebox(0,0)[l]{\textbf{Rows}}}
\put(40,303){\makebox(0,0)[l]{\textbf{Alternative}}}
\put(316,303){\makebox(0,0)[l]{\textbf{Gain (interval)}}}
\put(430,303){\makebox(0,0)[l]{\textbf{Raw}}}
\put(155,303){\makebox(0,0)[c]{Favors alternative}}
\put(256,303){\makebox(0,0)[c]{Favors paired ridge}}
\put(104.000,20.000){\color{ink!18}\rule{0.400pt}{273.000pt}}
\put(104,10){\makebox(0,0)[c]{$-200$}}
\put(154.000,20.000){\color{ink!18}\rule{0.400pt}{273.000pt}}
\put(154,10){\makebox(0,0)[c]{$-100$}}
\put(204.000,20.000){\color{ink!75}\rule{0.620pt}{273.000pt}}
\put(204,10){\makebox(0,0)[c]{$0$}}
\put(254.000,20.000){\color{ink!18}\rule{0.400pt}{273.000pt}}
\put(254,10){\makebox(0,0)[c]{$100$}}
\put(304.000,20.000){\color{ink!18}\rule{0.400pt}{273.000pt}}
\put(304,10){\makebox(0,0)[c]{$200$}}
\put(0,281){\makebox(0,0)[l]{\textbf{512}}}
\put(40,281){\makebox(0,0)[l]{Direct ridge}}
\put(185.557,280.450){\color{green}\rule{36.885pt}{1.100pt}}
\put(185.157,278.300){\color{green}\rule{0.800pt}{5.400pt}}
\put(222.043,278.300){\color{green}\rule{0.800pt}{5.400pt}}
\put(201.800,278.800){\color{ink}\rule{4.400pt}{4.400pt}}
\put(316,281){\makebox(0,0)[l]{$0.0\ [-36.9, 36.9]$}}
\put(455,281){\makebox(0,0)[r]{$0.0$}}
\put(40,265){\makebox(0,0)[l]{Boosting}}
\put(176.965,264.450){\color{green}\rule{47.624pt}{1.100pt}}
\put(176.565,262.300){\color{green}\rule{0.800pt}{5.400pt}}
\put(224.189,262.300){\color{green}\rule{0.800pt}{5.400pt}}
\put(198.571,262.800){\color{ink}\rule{4.400pt}{4.400pt}}
\put(316,265){\makebox(0,0)[l]{$-6.5\ [-54.1, 41.2]$}}
\put(455,265){\makebox(0,0)[r]{$-7.4$}}
\put(40,249){\makebox(0,0)[l]{Boosting+}}
\put(176.238,248.450){\color{green}\rule{47.564pt}{1.100pt}}
\put(175.838,246.300){\color{green}\rule{0.800pt}{5.400pt}}
\put(223.402,246.300){\color{green}\rule{0.800pt}{5.400pt}}
\put(197.812,246.800){\color{ink}\rule{4.400pt}{4.400pt}}
\put(316,249){\makebox(0,0)[l]{$-8.0\ [-55.6, 39.7]$}}
\put(455,249){\makebox(0,0)[r]{$-9.1$}}
\put(40,233){\makebox(0,0)[l]{Random trees}}
\put(182.240,232.450){\color{green}\rule{40.573pt}{1.100pt}}
\put(181.840,230.300){\color{green}\rule{0.800pt}{5.400pt}}
\put(222.413,230.300){\color{green}\rule{0.800pt}{5.400pt}}
\put(200.324,230.800){\color{ink}\rule{4.400pt}{4.400pt}}
\put(316,233){\makebox(0,0)[l]{$-3.0\ [-43.6, 37.7]$}}
\put(455,233){\makebox(0,0)[r]{$-2.4$}}
\put(40,217){\makebox(0,0)[l]{Policy tree}}
\put(182.240,216.450){\color{green}\rule{40.573pt}{1.100pt}}
\put(181.840,214.300){\color{green}\rule{0.800pt}{5.400pt}}
\put(222.413,214.300){\color{green}\rule{0.800pt}{5.400pt}}
\put(200.324,214.800){\color{ink}\rule{4.400pt}{4.400pt}}
\put(316,217){\makebox(0,0)[l]{$-3.0\ [-43.6, 37.7]$}}
\put(455,217){\makebox(0,0)[r]{$-2.4$}}
\put(0,188){\makebox(0,0)[l]{\textbf{1,024}}}
\put(0.000,202.000){\color{ink!45}\rule{455.000pt}{0.450pt}}
\put(40,188){\makebox(0,0)[l]{Direct ridge}}
\put(186.525,187.450){\color{green}\rule{89.791pt}{1.100pt}}
\put(186.125,185.300){\color{green}\rule{0.800pt}{5.400pt}}
\put(275.916,185.300){\color{green}\rule{0.800pt}{5.400pt}}
\put(229.289,185.800){\color{ink}\rule{4.400pt}{4.400pt}}
\put(316,188){\makebox(0,0)[l]{$55.0\ [-35.0, 144.7]$}}
\put(455,188){\makebox(0,0)[r]{$74.0$}}
\put(40,172){\makebox(0,0)[l]{Boosting}}
\put(112.160,171.450){\color{green}\rule{94.223pt}{1.100pt}}
\put(111.760,169.300){\color{green}\rule{0.800pt}{5.400pt}}
\put(205.982,169.300){\color{green}\rule{0.800pt}{5.400pt}}
\put(156.959,169.800){\color{ink}\rule{4.400pt}{4.400pt}}
\put(316,172){\makebox(0,0)[l]{$-89.7\ [-183.7, 4.8]$}}
\put(455,172){\makebox(0,0)[r]{$-100.6$}}
\put(40,156){\makebox(0,0)[l]{Boosting+}}
\put(108.730,155.450){\color{green}\rule{96.252pt}{1.100pt}}
\put(108.330,153.300){\color{green}\rule{0.800pt}{5.400pt}}
\put(204.582,153.300){\color{green}\rule{0.800pt}{5.400pt}}
\put(154.538,153.800){\color{ink}\rule{4.400pt}{4.400pt}}
\put(316,156){\makebox(0,0)[l]{$-94.5\ [-190.6, 2.0]$}}
\put(455,156){\makebox(0,0)[r]{$-111.2$}}
\put(40,140){\makebox(0,0)[l]{Random trees}}
\put(150.179,139.450){\color{green}\rule{92.667pt}{1.100pt}}
\put(149.779,137.300){\color{green}\rule{0.800pt}{5.400pt}}
\put(242.446,137.300){\color{green}\rule{0.800pt}{5.400pt}}
\put(194.294,137.800){\color{ink}\rule{4.400pt}{4.400pt}}
\put(316,140){\makebox(0,0)[l]{$-15.0\ [-107.7, 77.7]$}}
\put(455,140){\makebox(0,0)[r]{$0.3$}}
\put(40,124){\makebox(0,0)[l]{Policy tree}}
\put(182.648,123.450){\color{green}\rule{106.370pt}{1.100pt}}
\put(182.248,121.300){\color{green}\rule{0.800pt}{5.400pt}}
\put(288.618,121.300){\color{green}\rule{0.800pt}{5.400pt}}
\put(233.709,121.800){\color{ink}\rule{4.400pt}{4.400pt}}
\put(316,124){\makebox(0,0)[l]{$63.8\ [-42.8, 170.1]$}}
\put(455,124){\makebox(0,0)[r]{$78.7$}}
\put(0,95){\makebox(0,0)[l]{\textbf{2,048}}}
\put(0.000,109.000){\color{ink!45}\rule{455.000pt}{0.450pt}}
\put(40,95){\makebox(0,0)[l]{Direct ridge}}
\put(184.619,94.450){\color{green}\rule{91.850pt}{1.100pt}}
\put(184.219,92.300){\color{green}\rule{0.800pt}{5.400pt}}
\put(276.069,92.300){\color{green}\rule{0.800pt}{5.400pt}}
\put(228.411,92.800){\color{ink}\rule{4.400pt}{4.400pt}}
\put(316,95){\makebox(0,0)[l]{$53.2\ [-38.8, 145.0]$}}
\put(455,95){\makebox(0,0)[r]{$67.5$}}
\put(40,79){\makebox(0,0)[l]{Boosting}}
\put(111.057,78.450){\color{green}\rule{96.412pt}{1.100pt}}
\put(110.657,76.300){\color{green}\rule{0.800pt}{5.400pt}}
\put(207.069,76.300){\color{green}\rule{0.800pt}{5.400pt}}
\put(156.951,76.800){\color{ink}\rule{4.400pt}{4.400pt}}
\put(316,79){\makebox(0,0)[l]{$-89.7\ [-185.9, 7.0]$}}
\put(455,79){\makebox(0,0)[r]{$-100.0$}}
\put(40,63){\makebox(0,0)[l]{Boosting+}}
\put(107.693,62.450){\color{green}\rule{97.339pt}{1.100pt}}
\put(107.293,60.300){\color{green}\rule{0.800pt}{5.400pt}}
\put(204.633,60.300){\color{green}\rule{0.800pt}{5.400pt}}
\put(154.044,60.800){\color{ink}\rule{4.400pt}{4.400pt}}
\put(316,63){\makebox(0,0)[l]{$-95.5\ [-192.7, 2.1]$}}
\put(455,63){\makebox(0,0)[r]{$-110.6$}}
\put(40,47){\makebox(0,0)[l]{Random trees}}
\put(150.810,46.450){\color{green}\rule{95.710pt}{1.100pt}}
\put(150.410,44.300){\color{green}\rule{0.800pt}{5.400pt}}
\put(246.120,44.300){\color{green}\rule{0.800pt}{5.400pt}}
\put(196.452,44.800){\color{ink}\rule{4.400pt}{4.400pt}}
\put(316,47){\makebox(0,0)[l]{$-10.7\ [-106.4, 85.1]$}}
\put(455,47){\makebox(0,0)[r]{$2.8$}}
\put(40,31){\makebox(0,0)[l]{Policy tree}}
\put(175.109,30.450){\color{green}\rule{106.015pt}{1.100pt}}
\put(174.709,28.300){\color{green}\rule{0.800pt}{5.400pt}}
\put(280.724,28.300){\color{green}\rule{0.800pt}{5.400pt}}
\put(225.974,28.800){\color{ink}\rule{4.400pt}{4.400pt}}
\put(316,31){\makebox(0,0)[l]{$48.3\ [-57.8, 154.3]$}}
\put(455,31){\makebox(0,0)[r]{$67.4$}}
\end{picture}\endgroup\par
\ifdefined\pdfliteral\pdfliteral direct {EMC}\fi
\captext{\textbf{Figure~\thefigure.}\enspace \textbf{Paired ridge minus each alternative.} Clipped gain in millionths of pinball loss. Squares give estimates and horizontal lines give simultaneous intervals with a common zero. Positive favors paired ridge. Numerical intervals round outwards. The last column gives the raw difference for the same decisions.}

The five alternatives receive one training example per root at 512, two equally weighted examples at 1,024 and all three members with their original weights at 2,048. Responses are divided by $b$ and total weight is one per root. Boosting uses 80 stages with up to 15 leaves, randomized trees use 96 trees of depth at most 14 and the policy tree searches weighted octiles to depth four. All fits use the same split without tuning. For each alternative we take both signs of the paired difference from paired ridge and divide by $2b$ before inversion. The lower limits for history changes use the same scale. The best alternative has the smallest gap, so we take minima of lower and upper endpoints separately.

Enriching boosting features gives $1.5\ [-93.7, 96.8]$, $4.8\ [-185.7, 195.4]$, $5.8\ [-188.0, 199.6]$ millionths in order. Subtract opposite endpoints to obtain these intervals.
\newpage
\subsection{Do larger windows help across methods?}\label{profiles}
Let $p_{kt}$ be the weighted root payoff of procedure $k$ at window $t$. The score for $s\to t$ is $p_{kt}-p_{ks}$. It also equals the reduction in regret because the full-information benchmark stays fixed. All procedures reuse the same forecasts. The rows are dependent. This secondary check asks separately whether both steps help for every method and whether the endpoint change helps for every method.

\tablemark{steps}\tabstart\setlength{\tabcolsep}{2pt}\begin{tabular*}{\linewidth}{@{\extracolsep{\fill}}lrrr@{}}
\toprule Rule & $512\to1{,}024$ & $1{,}024\to2{,}048$ & $512\to2{,}048$\\\midrule
Paired ridge & $146.1\,/\, 57.3\,/\, 117.4$ & $-7.5\,/\, -62.0\,/\, -10.0$ & $138.6\,/\, 51.3\,/\, 107.5$\\
Direct ridge & $91.2\,/\, -26.0\,/\, 43.4$ & $-5.7\,/\, -76.7\,/\, -3.5$ & $85.4\,/\, -30.3\,/\, 40.0$\\
Boosting & $229.4\,/\, 115.3\,/\, 210.7$ & $-7.5\,/\, -75.6\,/\, -10.5$ & $221.9\,/\, 107.6\,/\, 200.1$\\
Boosting+ & $232.7\,/\, 117.9\,/\, 219.5$ & $-6.5\,/\, -75.7\,/\, -10.5$ & $226.2\,/\, 110.7\,/\, 209.0$\\
Random trees & $158.2\,/\, 31.9\,/\, 114.7$ & $-11.8\,/\, -75.2\,/\, -12.4$ & $146.4\,/\, 20.1\,/\, 102.3$\\
Policy tree & $79.4\,/\, -27.9\,/\, 36.3$ & $8.0\,/\, -66.9\,/\, 1.4$ & $87.3\,/\, -24.8\,/\, 37.7$\\
\bottomrule\end{tabular*}\tabend
\tabletext{\textbf{Within-rule improvements.} Each cell gives clipped gain / simultaneous lower limit / raw gain in millionths. Positive favors the longer window. Paired ridge retains its primary tests. The other 15 changes use the separate secondary allocation within the same family.}
The equal-weight descriptive averages are $156.2, -5.2, 151.0$ clipped and $123.7, -7.6, 116.1$ raw. The smallest of the twelve adjacent lower limits is $-76.7$. Direct ridge has the weakest second step. Neither claim is established across all six methods. Only the policy tree has a positive second-step estimate, also unresolved.
\tablemark{other}\tabstart\setlength{\tabcolsep}{2pt}\begin{tabular*}{\linewidth}{@{\extracolsep{\fill}}llrrrrrr@{}}
\toprule Rows & Rule & Risk & Gain & Lower & Raw & Agree & Share\\\midrule
$512$ & Direct ridge & $0.286996$ & $-3.0$ & $-28.6$ & $-2.4$ & $100.0$ & $-0.1$\\
 & Boosting & $0.286989$ & $3.5$ & $-29.3$ & $5.0$ & $98.5$ & $0.1$\\
 & Boosting+ & $0.286987$ & $5.0$ & $-27.7$ & $6.7$ & $98.5$ & $0.2$\\
 & Random trees & $0.286994$ & $0.0$ & $-18.5$ & $0.0$ & $99.6$ & $0.0$\\
 & Policy tree & $0.286994$ & $0.0$ & $-18.5$ & $0.0$ & $99.6$ & $0.0$\\
$1,024$ & Direct ridge & $0.286953$ & $88.2$ & $-22.2$ & $41.0$ & $85.1$ & $3.2$\\
 & Boosting & $0.286778$ & $232.9$ & $125.2$ & $215.6$ & $83.5$ & $8.4$\\
 & Boosting+ & $0.286767$ & $237.7$ & $129.4$ & $226.2$ & $82.8$ & $8.6$\\
 & Random trees & $0.286879$ & $158.2$ & $40.4$ & $114.7$ & $84.8$ & $5.7$\\
 & Policy tree & $0.286957$ & $79.4$ & $-20.7$ & $36.3$ & $77.3$ & $2.9$\\
$2,048$ & Direct ridge & $0.286956$ & $82.5$ & $-26.8$ & $37.5$ & $83.1$ & $3.0$\\
 & Boosting & $0.286789$ & $225.4$ & $117.6$ & $205.1$ & $81.5$ & $8.1$\\
 & Boosting+ & $0.286778$ & $231.2$ & $122.5$ & $215.7$ & $81.2$ & $8.3$\\
 & Random trees & $0.286891$ & $146.4$ & $28.7$ & $102.3$ & $82.2$ & $5.3$\\
 & Policy tree & $0.286956$ & $87.3$ & $-17.9$ & $37.7$ & $76.6$ & $3.1$\\
\bottomrule\end{tabular*}\tabend
\tabletext{\textbf{Alternatives against the best constant.} Risk in original units. Gain, lower limit and raw gap in millionths. Agree is percentage action agreement with paired ridge. Share is descriptive percentage of the common clipped oracle opportunity. Only a strictly positive lower limit establishes superiority to the best constant.}

\newpage
\subsection{Action transitions and contributions}\label{exchange}
Rows show the earlier action and columns the later action. The first entry is weighted frequency in percent, rounded to one decimal. A displayed zero may hide a rare switch. The next two entries are the signed contributions to the clipped and raw gains, in millionths of pinball loss. They include the probability of the transition. A rare switch can contribute more than a frequent one. Diagonal decisions contribute zero. For example, the direct N-to-W entry contributes $136.3\times10^{-6}=0.0001363$ to expected bounded saving.

\tablemark{move1}\tabletext{$512\to1{,}024$\ visible rows. Clipped payoffs improve on 16.4\% and fall on 12.8\% of the weighted sample. The corresponding raw frequencies are 16.4\% and 12.8\%.}
\tabstart\setlength{\tabcolsep}{2pt}\begin{tabular*}{\linewidth}{@{\extracolsep{\fill}}lrrrr@{}}
\toprule From $\backslash$ to & N & G & C3 & W\\\midrule
N & $70.8\,/\, 0.0\,/\, 0.0$ & $0.1\,/\, 0.4\,/\, -1.0$ & $0.4\,/\, 1.6\,/\, 3.3$ & $28.4\,/\, 141.9\,/\, 111.7$\\
G & $0.0\,/\, 0.1\,/\, 0.1$ & $0.0\,/\, 0.0\,/\, 0.0$ & $0.1\,/\, 0.9\,/\, 2.7$ & $0.1\,/\, 0.9\,/\, 0.4$\\
C3 & $0.0\,/\, 0.0\,/\, 0.0$ & $0.0\,/\, 0.0\,/\, 0.0$ & $0.0\,/\, 0.0\,/\, 0.0$ & $0.0\,/\, 0.0\,/\, 0.0$\\
W & $0.0\,/\, 0.4\,/\, 0.4$ & $0.0\,/\, 0.0\,/\, 0.0$ & $0.0\,/\, 0.0\,/\, 0.0$ & $0.0\,/\, 0.0\,/\, 0.0$\\
\bottomrule\end{tabular*}\tabend
\tablemark{move2}\tabletext{$1{,}024\to2{,}048$\ visible rows. Clipped payoffs improve on 4.8\% and fall on 4.8\% of the weighted sample. The corresponding raw frequencies are 4.8\% and 4.8\%.}
\tabstart\setlength{\tabcolsep}{2pt}\begin{tabular*}{\linewidth}{@{\extracolsep{\fill}}lrrrr@{}}
\toprule From $\backslash$ to & N & G & C3 & W\\\midrule
N & $66.2\,/\, 0.0\,/\, 0.0$ & $0.3\,/\, -5.0\,/\, -8.1$ & $0.3\,/\, 0.8\,/\, 0.2$ & $4.1\,/\, 1.0\,/\, -7.9$\\
G & $0.0\,/\, 0.9\,/\, 2.5$ & $0.1\,/\, 0.0\,/\, 0.0$ & $0.0\,/\, -0.3\,/\, -0.1$ & $0.0\,/\, 0.1\,/\, 0.2$\\
C3 & $0.1\,/\, 1.7\,/\, 3.1$ & $0.0\,/\, 0.1\,/\, 0.1$ & $0.3\,/\, 0.0\,/\, 0.0$ & $0.0\,/\, 0.0\,/\, 0.0$\\
W & $4.8\,/\, -6.9\,/\, -0.3$ & $0.0\,/\, 0.1\,/\, 0.3$ & $0.0\,/\, 0.0\,/\, 0.0$ & $23.8\,/\, 0.0\,/\, 0.0$\\
\bottomrule\end{tabular*}\tabend
\tablemark{move3}\tabletext{$512\to2{,}048$\ visible rows. Clipped payoffs improve on 16.2\% and fall on 12.6\% of the weighted sample. The corresponding raw frequencies are 16.2\% and 12.7\%.}
\tabstart\setlength{\tabcolsep}{2pt}\begin{tabular*}{\linewidth}{@{\extracolsep{\fill}}lrrrr@{}}
\toprule From $\backslash$ to & N & G & C3 & W\\\midrule
N & $71.0\,/\, 0.0\,/\, 0.0$ & $0.4\,/\, -3.7\,/\, -6.1$ & $0.5\,/\, 3.6\,/\, 5.2$ & $27.7\,/\, 136.3\,/\, 103.9$\\
G & $0.0\,/\, 0.3\,/\, 0.6$ & $0.0\,/\, 0.0\,/\, 0.0$ & $0.1\,/\, 0.8\,/\, 2.9$ & $0.1\,/\, 1.0\,/\, 0.7$\\
C3 & $0.0\,/\, 0.0\,/\, 0.0$ & $0.0\,/\, 0.0\,/\, 0.0$ & $0.0\,/\, 0.0\,/\, 0.0$ & $0.0\,/\, 0.0\,/\, 0.0$\\
W & $0.0\,/\, 0.4\,/\, 0.4$ & $0.0\,/\, 0.0\,/\, 0.0$ & $0.0\,/\, 0.0\,/\, 0.0$ & $0.0\,/\, 0.0\,/\, 0.0$\\
\bottomrule\end{tabular*}\tabend

\newpage
\subsection{Cancellations and returns}\label{totals}
Within the four-action menu the direct change from N to W contributes $136.3$ of the $138.6$ millionths saved. Sum contributions in each of Tables~\ref{move1}--\ref{move3} before rounding. For the direct comparison, a member that changes action and then returns to its first choice contributes zero. Such paths account for 4.9\% of the weighted sample. Adding adjacent tables cell by cell loses the paths connecting their endpoints. Offering W changes the menu (Appendix~\ref{tails}). Counting switches instead holds the menu fixed. The two payoff changes telescope on every root. With $T=P-Q$ and $A=D-P$,
\begin{equation}\label{stepcov}
 \sum (D-Q)^2 = \sum T^2+2\sum TA+\sum A^2 .
\end{equation}
The cross term also enters the centered sum. We invert the paired endpoint score directly. Summing confidence limits or treating the steps as independent would discard this dependence.

\lead{Units and totals.}
The three totals in table order are $146.1,-7.5,138.6$ in bounded millionths and $117.4,-10.0,107.5$ before clipping. Of 55,296 histories, 2,716 leave and then return to the initial action, accounting for 3,629 of 73,728 quarter units. In Equation~\eqref{stepcov} $Q,P,D$ denote weighted root payoffs in order of increasing visibility.

\lead{Computational comparison.}
All six rules reuse the same forecasts. In one implementation, excluding common feature construction, fitting and prediction took 1.2 CPU seconds for paired ridge and 437 for the five alternatives together. These measurements depend on implementation and do not include issuing the candidate forecasts.

\section*{Code and data availability}\addcontentsline{toc}{section}{Code and data availability}\label{availability}
The \mbox{\href{https://github.com/relooking/tsfm-intervention-value}{companion repository}} contains code and reproduction instructions. Some historical estimates are reported only. Aggregates support checks of score differences, German uncertainty estimates and exploratory regret bounds. Grouped decision scores recover the limits conditional on the fitted rules, including both capture intervals. Reconstructing paired intervals in Section~\ref{threeway} requires individual losses or a new run. Exact input replay, refitting and rescoring require separate records. The repository excludes individual weather records, model weights, histories and forecast arrays.

\lead{Data and artwork credits.}
The sensor example draws on earlier exploratory work on representations. The decision calculations use established methods for comparing fixed procedures. We credit Deutscher Wetterdienst, Climate Data Center, for the 20 December 2026 soil and solar products \cite{dwd1,dwd2} under \href{https://creativecommons.org/licenses/by/4.0/}{CC BY 4.0} (\href{https://opendata.dwd.de/climate_environment/CDC/Terms_of_use.pdf}{CDC terms}). We selected sites, filtered and aligned series, converted solar units, sampled origins, scaled scores and aggregated comparisons including the 19-site sensitivity. US observations come from NOAA NCEI USCRN Hourly02, 11 December 2026 vintage \cite{noaa,diamond,bell}. We screened, aligned, internally interpolated, shifted, scaled and summarized the observations. Seven illustrations use IBM Plex Sans, copyright 2017 IBM Corp. (SIL Open Font License 1.1). Source-specific terms apply separately from any rights in the authors' work.


\begin{thebibliography}{99}
\small\setlength{\itemsep}{0pt}\setlength{\parskip}{0pt}\setlength{\parsep}{0pt}\setlength{\baselineskip}{11.4pt}
\bibitem{importance} Y.-H. Choi, K.-H. Park and Y. Cho. Rethinking Cross-Channel Importance in Time-Series Forecasting. \arx{2609.32187}, 2026.
\bibitem{mind} X. Zhu et al. Mind the Gap: Isolating, Assessing and Improving Cross-Variate In-Context Learning for Multivariate Time-Series Foundation Models. \arx{2612.10921}, 2026.
\bibitem{chronos} A. F. Ansari et al. Chronos-2: From Univariate to Universal Forecasting. \arx{2510.15821}, 2025.
\bibitem{copies} G.-Y. Chen and Y.-F. Yeh. Covariate Copies Count as Evidence in Time-Series Foundation Models. \href{https://zenodo.org/records/23117361}{Zenodo 23117361}, version 2, 2026.
\bibitem{dai} X. Dai, Y. Liu, Z. Dong, J.-M. Yang and Q. Xu. A Unified Scaling Law for Time Series Foundation Models. \arx{2610.05269}, 2026.
\bibitem{fore} M. Fore, J. M. Inder, M. Nair, P. Vaddamanu and S. Keshava. Pooling Helps, Learned Weighting Hurts In-Context: Decomposing Group Attention. FMTS Workshop at NeurIPS, 2026. \arx{2610.01831}, 2026.
\bibitem{fail} J. Choi, J. Jang, S. Lee and T. Kim. When Time Series Foundation Models Fail Under Cross-Channel Dependence. \arx{2611.39397}, 2026.
\bibitem{gneiting} T. Gneiting. Making and evaluating point forecasts. \emph{Journal of the American Statistical Association} 106(494), 746--762, 2011. \href{https://doi.org/10.1198/jasa.2011.r10138}{doi:10.1198/jasa.2011.r10138}.
\bibitem{holzmann} H. Holzmann and M. Eulert. The role of the information set for forecasting, with applications to risk management. \emph{Annals of Applied Statistics} 8(1), 2014. \href{https://doi.org/10.1214/13-AOAS709}{doi:10.1214/13-AOAS709}.
\bibitem{xu} Y. Xu, S. Zhao, J. Song, R. Stewart and S. Ermon. A theory of usable information under computational constraints. \emph{ICLR}, 2020. \arx{2002.10689}.
\bibitem{ash} A. Ashukha, A. Lyzhov, D. Molchanov and D. Vetrov. Pitfalls of In-Domain Uncertainty Estimation and Ensembling in Deep Learning. ICLR, 2020. \arx{2002.06470}.
\bibitem{puke} T. Dimitriadis and M. Puke. Statistical Inference for Score Decompositions. \arx{2603.04275}, 2026.
\bibitem{giles} M. B. Giles and T. Goda. Decision-making under uncertainty: using MLMC for efficient estimation of EVPPI. \emph{Statistics and Computing} 29, 739--751, 2019. \href{https://doi.org/10.1007/s11222-018-9835-1}{doi:10.1007/s11222-018-9835-1}.
\bibitem{noaa} NOAA National Centers for Environmental Information. US Climate Reference Network. \href{https://www.ncei.noaa.gov/pub/data/uscrn/products/hourly02/README.txt}{Hourly02 product and field definitions}. Archive vintage 11 December 2026.
\bibitem{dwd1} Deutscher Wetterdienst, Climate Data Center. \href{https://opendata.dwd.de/climate_environment/CDC/observations_germany/climate/hourly/soil_temperature/}{Hourly soil temperature observations in Germany}. Product description v24.03. Recent series retrieved 20 December 2026.
\bibitem{dwd2} Deutscher Wetterdienst, Climate Data Center. \href{https://opendata.dwd.de/climate_environment/CDC/observations_germany/climate/10_minutes/solar/}{Ten-minute solar observations in Germany}. Product description v24.03. Recent series retrieved 20 December 2026.
\bibitem{timestral} Mistral AI. \emph{Timestral, 209 million parameters}. Model card. Accessed 24 December 2026.
\bibitem{timesfm} Google Research. \emph{TimesFM 3.0 for PyTorch}. Model card. Accessed 24 December 2026.
\bibitem{toto} Datadog. \emph{Toto 2.0, 313 million parameters}. Model card. Accessed 24 December 2026.
\bibitem{geiger} A. Geiger, H. Lu, T. Icard and C. Potts. Causal abstractions of neural networks. \emph{Advances in Neural Information Processing Systems} 34, 2021.
\bibitem{strobl} C. Strobl, A.-L. Boulesteix, T. Kneib, T. Augustin and A. Zeileis. Conditional variable importance for random forests. \emph{BMC Bioinformatics} 9, 307, 2008.
\bibitem{cover} T. M. Cover and P. E. Hart. Nearest neighbor pattern classification. \emph{IEEE Transactions on Information Theory} 13, 21--27, 1967.
\bibitem{diamond} H. J. Diamond et al. U.S. Climate Reference Network after One Decade of Operations: Status and Assessment. \emph{Bulletin of the American Meteorological Society} 94, 489--498, 2013. \href{https://doi.org/10.1175/BAMS-D-12-00170.1}{doi:10.1175/BAMS-D-12-00170.1}.
\bibitem{bell} J. E. Bell et al. U.S. Climate Reference Network Soil Moisture and Temperature Observations. \emph{Journal of Hydrometeorology} 14, 977--988, 2013. \href{https://doi.org/10.1175/JHM-D-12-0146.1}{doi:10.1175/JHM-D-12-0146.1}.
\bibitem{omission} R. Schl\"uter, E. Beck and H. Ney. Upper and Lower Tight Error Bounds for Feature Omission with an Extension to Context Reduction. \emph{IEEE Transactions on Pattern Analysis and Machine Intelligence} 41(2), 502--514, 2019. \href{https://doi.org/10.1109/TPAMI.2017.2788434}{doi:10.1109/TPAMI.2017.2788434}.
\end{thebibliography}
\end{document}